\documentclass[10pt,twocolumn,letterpaper]{article}

\usepackage[pagenumbers]{cvpr} 

\usepackage{xspace}
\newcommand{\method}{CoFI\xspace}
\usepackage{cuted}         
\newcommand{\cone}{c}   
\newcommand{\ctwo}{c'}
\usepackage[T1]{fontenc}
\usepackage{multirow}
\usepackage{listings}
\definecolor{tabblue}{HTML}{1F77B4}
\definecolor{taborange}{HTML}{FF7F0E}
\definecolor{tabgreen}{HTML}{2CA02C}
\definecolor{tabpurple}{HTML}{9467BD}
\definecolor{fignftgrey}{HTML}{B3B9C1}
\definecolor{figinjgreen}{HTML}{7FA4D2}
\definecolor{figcofired}{HTML}{1F5FAD}
\newcommand{\vold}{v_{\mathrm{old}}}
\newcommand{\vref}{v_{\mathrm{ref}}}

\AtEndPreamble{
    \crefname{appendix}{Appendix}{Appendices}
    \Crefname{appendix}{Appendix}{Appendices}
    \crefname{subappendix}{Appendix}{Appendices}
    \Crefname{subappendix}{Appendix}{Appendices}
}

\usepackage{colortbl}
\newcommand{\rowsep}{\arrayrulecolor{black!45}\specialrule{0.4pt}{0.6pt}{0.6pt}\arrayrulecolor{black}}

\definecolor{cvprblue}{rgb}{0.21,0.49,0.74}
\usepackage[pagebackref,breaklinks,colorlinks,allcolors=cvprblue]{hyperref}
\usepackage{etoc}

\def\confName{CVPR}
\def\confYear{2027}

\title{Counterfactual First-Success Injection for Text-to-Image Diffusion RL}

\author{Hayeon Jeong\textsuperscript{1} \qquad Jong-Seok Lee\textsuperscript{1}\thanks{Corresponding authors.} \qquad Cho-Jui Hsieh\textsuperscript{2}{\unskip$^*$} \\
\textsuperscript{1}Yonsei University \qquad \textsuperscript{2}University of California, Los Angeles  \\
{\tt\small \{hayeon.jeong, jong-seok.lee\}@yonsei.ac.kr \quad chohsieh@cs.ucla.edu}
}

\begin{document}
\maketitle
\etocdepthtag.toc{mainmatter}
\begin{strip}
  \centering
  \setlength{\abovecaptionskip}{\dimexpr\abovecaptionskip-6pt\relax}
  \includegraphics[width=\textwidth]{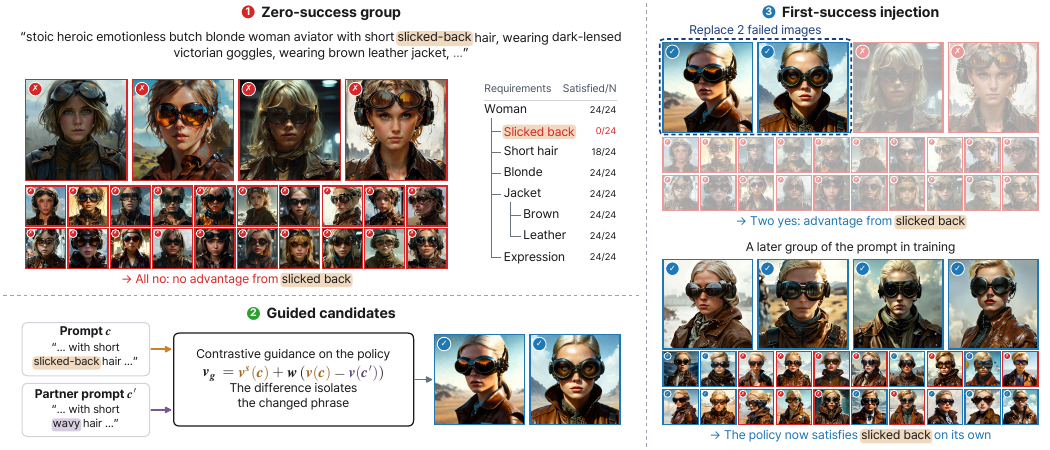}
  \captionof{figure}{\textbf{\method on a Zero-Success Group.} (1)~A long prompt $\cone$, $N=24$ images drawn from it and its requirement tree with satisfied counts. No image satisfies \emph{slicked back} (red frames), so this requirement adds no advantage. (2)~Candidates drawn toward $\cone$ and away from its partner $\ctwo$, which differs in the shaded phrase. Two of them satisfy the requirement (blue frames). (3)~They replace failed images (dashed box), and the requirement now adds advantage. Faded images repeat (1), and the bottom grid is a later group of this prompt.}
  \label{fig:teaser}
\end{strip}

\def\abstract{%
   \iftoggle{cvprpagenumbers}{}{%
     \thispagestyle{empty}
   }
   \centerline{\large\bf Abstract}%
   \vspace*{0.2pt}\noindent%
   \it\ignorespaces%
}
\begin{abstract}
Group-relative reinforcement learning (RL) has been widely used to post-train text-to-image models. These methods sample multiple images for one prompt and learn from differences in their rewards. For text-image alignment, the reward often comes from a vision-language model (VLM) judge that checks each requirement of the prompt. However, when no image satisfies a requirement, that requirement provides no learning signal, and the model rarely produces a first satisfying image on its own. We observe that the model itself can satisfy many such requirements when it samples with guidance whose negative prompt is a counterfactual partner that differs from the prompt only in the failed requirement. We therefore propose Counterfactual First-Success Injection (\method). When no image satisfies a requirement, \method generates additional images using the partner as the negative prompt and injects only those that satisfy the requirement into the group. \method trains on these images with DiffusionNFT, replaying them when the same failure recurs and giving full credit to images that satisfy every requirement. From the prompt alone and without guidance, the trained model satisfies held-out requirements of this kind on 43.9\% of images, compared with 39.8\% for DiffusionNFT. Its images also satisfy more of the prompt's requirements, with similar image quality. It outscores DiffusionNFT on GenEval, DPG-Bench and Arena-T2I Hard, whose prompts it never trained on.
\end{abstract}
\vspace{-16.5pt}\kern0pt
    
\section{Introduction}
\label{sec:intro}

Diffusion and flow-matching models~\cite{lipman2022flowmatching,liu2022rectifiedflow,esser2024sd3} have emerged as the dominant paradigm for text-to-image generation. Reinforcement learning (RL) has been widely used to post-train them by maximizing a reward for text-image alignment or human preference on the images they generate~\cite{black2023ddpo,fan2023dpok,liu2025flowgrpo,xue2025dancegrpo,zheng2025diffusionnft,wu2025qwenimage,hunyuan2025hunyuanimage3,gao2025seedream3}. Most recent methods compare this reward within a group of images drawn for one prompt, moving the policy toward the images that score above the group mean~\cite{liu2025flowgrpo,xue2025dancegrpo,zheng2025diffusionnft}. For text-image alignment, the reward commonly comes from a vision-language model (VLM) judge that answers one question for each requirement of the prompt~\cite{hu2023tifa,cho2023dsg,feng2025rubricrl,ban2026arenat2ihard}. A requirement therefore gives a learning signal only when some images in the group satisfy it and others fail it.

Most of these methods have been trained and evaluated on short prompts for tasks such as compositional generation~\cite{ghosh2023geneval}, visual text rendering~\cite{liu2025flowgrpo} and human preference alignment~\cite{kirstain2023pickapic}. However, user prompts are becoming increasingly long and specify many requirements~\cite{hu2024ella,ban2026arenat2ihard}. On such prompts, the model may omit objects or replace rare attributes and relations with more common ones. When every image drawn for a prompt fails the same requirement, that requirement adds nothing to the reward of any image and contributes no learning signal. We call these images a \emph{zero-success group}. When we train DiffusionNFT~\cite{zheng2025diffusionnft} on such prompts, the policy improves on the requirements that some images in a group already satisfy. However, most requirements that start in a zero-success group stay zero-success later in training (\cref{sec:dead}).

Such a requirement contributes a learning signal only once some image satisfies it. In text-to-image RL, prior work widens exploration for every prompt~\cite{hu2026e2po,li2026explorenet,yu2025smartgrpo,wang2026promptrl,chae2025diffexp} rather than for the failed requirement. In this work, we propose Counterfactual First-Success Injection (\method), which obtains the first success of the failed requirement from the model's own weights.

The model may obtain such a success by drawing more samples or by guiding the sampling. DiffusionNFT draws its training images without guidance, and more samples yield a success for only a minority of such requirements. Classifier-free guidance (CFG)~\cite{ho2022cfg} yields more successes, but it strengthens the whole prompt rather than the failed requirement, which is only one part of a long prompt. We therefore guide sampling toward that part with a \emph{counterfactual partner} $\ctwo$, a prompt that differs from the original prompt $\cone$ only in the failed requirement, for example \emph{square windows} in place of \emph{round ones}. Adding the velocity difference $v(\cone)-v(\ctwo)$, which can cancel much of the shared content, to CFG gives contrastive guidance~\cite{wu2024contrastiveguidance} with $\ctwo$ as the negative prompt. With it, many of these requirements succeed within a few samples, more often than with CFG (\cref{sec:dead}).

Building on this observation, when a group is zero-success during RL training, \method samples a few candidates with contrastive guidance and injects those that the judge verifies in place of failed images (\cref{fig:teaser}). This injection fits DiffusionNFT because its per-image loss needs only the image, its reward and the velocity of the sampling policy at one noised point. To make the policy learn from these verified successes, \method gives full credit to an injected image that also passes every question the base model already passes and replays it whenever the prompt again forms a zero-success group (\cref{sec:weight}).

We train \method on Stable Diffusion 3.5 Medium~\cite{esser2024sd3} and evaluate the trained model without the partner or guidance on prompts held out from training. After training, it satisfies requirements that form zero-success groups with the base model in 43.9\% of its images, compared with 39.8\% for DiffusionNFT. Its images also satisfy 77.3\% of all the requirements of the prompt on average (74.9\% for DiffusionNFT), with similar image quality (\cref{sec:main}). \method scores above DiffusionNFT on GenEval, DPG-Bench and Arena-T2I Hard, whose prompts it never sees in training. In summary, our contributions are threefold:
\begin{itemize}[nosep,leftmargin=*,topsep=1pt]
\item We identify zero-success groups in group-relative RL on long text-to-image prompts and show that they persist throughout training (\cref{sec:dead}).
\item We introduce \method, which supplies the missing success with contrastive guidance away from a counterfactual partner of the prompt (\cref{sec:method}).
\item We show that \method improves text-image alignment on held-out prompts and public benchmarks (\cref{sec:exp}).
\end{itemize}

\section{Related Work}
\label{sec:related}

\paragraph{Group-Relative RL for Diffusion and Flow Models.}
Following Group Relative Policy Optimization (GRPO)~\cite{shao2024deepseekmath}, most RL methods for diffusion and flow models compare rewards within a group of images drawn for one prompt. To apply policy gradients, many of these methods discretize the reverse process as a stochastic differential equation, which gives each denoising step a Gaussian likelihood~\cite{black2023ddpo,fan2023dpok,liu2025flowgrpo,xue2025dancegrpo,li2025mixgrpo}. Follow-up work assigns credit to individual denoising steps~\cite{he2025tempflowgrpo,deng2026densegrpo,ding2025treegrpo,lyu2025multigrpo,hu2025b2diffurl} or reshapes the reward and its advantage~\cite{wang2025prefgrpo,zhao2026marble,liu2026promptecho,sun2026powerrl}. For text-image alignment, the reward often comes from a VLM judge that answers one question per requirement~\cite{hu2023tifa,cho2023dsg,feng2025rubricrl}. Benchmarks with long prompts score images with such judges~\cite{hu2024ella,ban2026arenat2ihard}. In contrast, forward-process methods avoid the likelihood and train with a flow-matching loss that depends on the reward~\cite{zheng2025diffusionnft,xue2025awm,bergmeister2026ram,fu2026flowawr}. We build \method on DiffusionNFT, whose loss needs no trajectory likelihood.

\vspace{-6pt}\kern0pt
\paragraph{Zero-Advantage Groups and Exploration.}
In RL with verifiable rewards for language models, a group whose samples all receive the same reward contributes no learning signal~\cite{mroueh2025revisitinggrpo,he2026advantagecollapse}. DAPO~\cite{yu2025dapo} filters out such groups and samples other prompts in their place. Other methods retain these groups and supply a success from outside the policy, such as an expert solution or its prefix~\cite{yan2025luffy,huang2025prefixrft,zhang2025bread,ma2025relift,wang2026pico} or a hint in the prompt~\cite{li2025questa,zhang2025stephint,wang2025hint,duc2026sort}. The policy's own rare successes can also serve as a prefix~\cite{hipo2026,setlur2026reuseflops} or be replayed in later groups~\cite{zhan2025exgrpo,li2025repo}. Self-training methods fine-tune a model on its own samples that pass a filter~\cite{yuan2023rft,gulcehre2023rest,sun2023dreamsync}. Text-to-image RL methods instead widen exploration by perturbing or rewriting the prompt~\cite{hu2026e2po,wang2026promptrl}, learning or searching the sampling noise~\cite{li2026explorenet,yu2025smartgrpo} or varying the guidance scale~\cite{chae2025diffexp}. However, they explore in every group. Like the methods that replay or filter the policy's own samples, \method takes the success from the policy itself. Unlike them, it draws the success with guidance toward the failed requirement and only for zero-success groups.

\paragraph{Guidance in Sampling and Training.}
CFG~\cite{ho2022cfg} steers sampling away from the unconditional velocity, and negative-prompt guidance steers it away from a chosen prompt~\cite{armandpour2023perpneg,liu2022composable,brack2023sega,koulischer2024dng,ban2024negativeprompts,li2024reneg,chen2025nag}. The negative prompt can be chosen by a VLM~\cite{park2025npc,chang2025dynamicneg} or built by degrading the positive prompt~\cite{han2026cdg}. For video, a language model can write it as a counterfactual of implausible motion~\cite{hao2025sdg}. Rare-concept methods likewise alter sampling to render concepts that default sampling misses~\cite{park2024r2f,ruan2025scorereplacement,jiang2026cidiff,kang2026dcr}. Contrastive guidance~\cite{wu2024contrastiveguidance} modifies CFG with a baseline prompt that differs in one detail, and \method uses the partner as this baseline. Guidance distillation~\cite{meng2022guidancedistill}, guidance-free training~\cite{chen2025gft} and on-policy distillation~\cite{fang2026flowopd,li2026diffusionopd,zhou2026opsd,zhou2026danceopd} instead remove guidance from inference by training the network to output a guided or teacher velocity. Concept Sliders~\cite{gandikota2023conceptsliders}, FocusDiff~\cite{pan2025focusdiff} and Di3PO~\cite{reddy2026di3po} train on prompt pairs that differ in one detail. \method uses guidance only to draw judge-verified candidates and keeps the guided velocity and the pair out of its loss (\cref{sec:injloss}).

\section{Preliminaries}
\label{sec:prelim}

\begin{figure*}[t]
  \centering
  \setlength{\abovecaptionskip}{\dimexpr\abovecaptionskip-5.9pt\relax}
  \includegraphics[width=\textwidth]{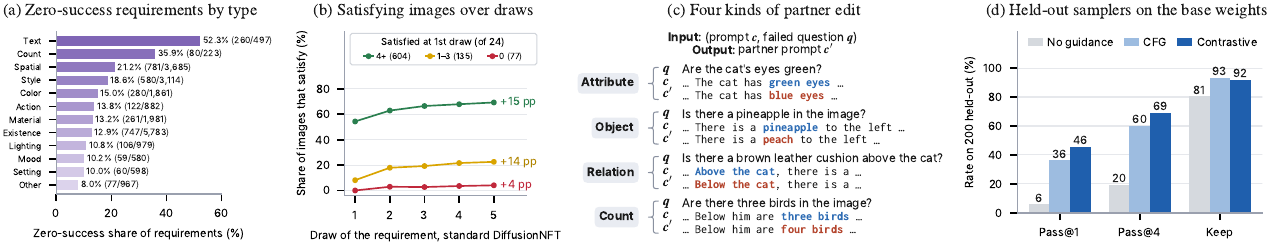}
  \caption{\textbf{Zero-Success Requirements, Partner Edits and Guided Sampling.} (a)~Zero-success share in four base-model images, by type, with zero-success/total in parentheses. (b)~Share of satisfying images over five draws under DiffusionNFT, grouped by satisfying images at the first draw (count in parentheses), with gains at right. (c)~One example per kind of partner edit, with the edited span of $\cone$ in blue and its replacement in $\ctwo$ in red. (d)~Pass@1, pass@4 and keep of the 200 held-out requirements for three samplers.}
  \label{fig:motivation}
\end{figure*}

\paragraph{Flow Matching and Guidance.}
We fine-tune Stable Diffusion~3.5 Medium~\cite{esser2024sd3}, a rectified-flow transformer~\cite{liu2022rectifiedflow,lipman2022flowmatching} that predicts a velocity. For a clean latent $x_0$, noise $\epsilon\sim\mathcal N(0,I)$ and a time $t\in[0,1]$, the model receives $x_t=(1-t)\,x_0+t\,\epsilon$ with a prompt $c$ and predicts $v(x_t,t,c)\approx\epsilon-x_0$. We also drop $x_t$ and $t$ from the notation when they are fixed and write $\varnothing$ for the empty prompt. To strengthen the prompt, CFG~\cite{ho2022cfg} replaces $v(c)$ by\predisplaypenalty=0
\begin{equation}
  v^{s}(c)=v(\varnothing)+s\,\big(v(c)-v(\varnothing)\big),
  \label{eq:cfg}
\end{equation}
with a guidance scale $s$, where $s=1$ is the unguided model. Contrastive guidance~\cite{wu2024contrastiveguidance} adds a term that points away from a negative prompt $c'$ that differs from $c$ in one detail,
\begin{equation}
  v_{g}(c,c')=v^{s}(c)+w\,\big(v(c)-v(c')\big),
  \label{eq:contrast}
\end{equation}
with a weight $w$; at $w=0$ it reduces to CFG.

\paragraph{DiffusionNFT.}
We use DiffusionNFT~\cite{zheng2025diffusionnft}, a recent online RL method that trains diffusion models in the forward process by contrasting positive and negative images. We apply it to a low-rank adapter (LoRA)~\cite{hu2021lora} on the base model. In each step a \emph{sampling policy} with velocity $\vold$, a slowly updated copy of the trained adapter $\theta$, draws a group of $N$ images for each prompt without guidance. A reward model scores each image $i$ with $R_i$. Its advantage $A_i$ is $R_i$ minus the group mean, divided by the standard deviation of the rewards of all images in the step. DiffusionNFT treats each image as a member of an imaginary positive subset with an \emph{optimality probability} $r_i=\tfrac12+\tfrac12\,\mathrm{clip}(A_i/5,-1,1)$, and of a negative subset otherwise. It then defines an implicit positive velocity $v_{+}=(1-\beta)\,\vold+\beta\,v_\theta$ and a negative velocity $v_{-}=(1+\beta)\,\vold-\beta\,v_\theta$, which mirror each other about $\vold$. We use $\beta=1$, so that $v_{+}=v_\theta$ and $v_{-}=2\,\vold-v_\theta$. It fits $v_{+}$ to the positive subset and $v_{-}$ to the negative subset, which weights each image by $r_i$ and $1-r_i$ in the loss
\begin{equation}
  \mathcal L(\theta)=\mathbb E_{i,t}\Big[r_i\,\|v_{+}-v^{(i)}\|^2+(1-r_i)\,\|v_{-}-v^{(i)}\|^2\Big].
  \label{eq:nft}
\end{equation}
Here $v^{(i)}=\epsilon-x_0^{(i)}$ is the flow-matching target of the image $x_0^{(i)}$ at a noised point $(x_t,t)$. Setting the gradient of \cref{eq:nft} at one noised point of the image to zero gives the per-image form of the optimum in~\cite{zheng2025diffusionnft}
\begin{equation}
  v_\theta^{\ast}=\vold+(2r_i-1)\,\big(v^{(i)}-\vold\big).
  \label{eq:target}
\end{equation}
An image with $r_i>\tfrac12$ pulls $v_\theta$ toward $v^{(i)}$, one with $r_i<\tfrac12$ pushes it away, and one with $r_i=\tfrac12$ leaves it at $\vold$. As a result, the term of an image depends only on the image $x_0^{(i)}$, its optimality probability $r_i$ and $\vold$ at the noised point. Unlike policy-gradient methods~\cite{black2023ddpo,liu2025flowgrpo}, this loss needs neither the trajectory that produced the image nor the solver that ran it. \Cref{sec:method} uses this property to train on guided samples.

\section{Observations on Zero-Success Groups}
\label{sec:dead}

We first measure how often requirements form zero-success groups and whether a learning signal appears during training. We then examine whether guided sampling on the same weights can produce an image that satisfies the requirement.

\paragraph{Setup.}
Rather than short template prompts, we construct a pool of 10,017 long prompts from DiffusionDB~\cite{wang2022diffusiondb} and DOCCI~\cite{onoe2024docci}, with a mean of 83 words and 18 requirements (\cref{app:data}). Following DSG~\cite{cho2023dsg}, which checks a prompt through yes/no questions whose dependencies form a directed acyclic graph (DAG), we use a language model to write one question per requirement. For example, \emph{Are the windows round?} is a child of \emph{Are there windows?}. To score an image, a VLM judge (Qwen3.5-27B~\cite{qwen2026qwen35}) answers every question of the prompt. We take the judging instructions from Arena-T2I Hard~\cite{ban2026arenat2ihard} (\cref{app:prompts}). An image passes a question when the judge answers yes and no parent fails (\cref{app:judge}). The image \emph{satisfies} a requirement when it passes its question and the questions below it. Its \emph{keep} rate is the share that it passes among the prompt's other questions that the base model already passes. We write $y_i^{q}=1$ when an image $x_0^{(i)}$ passes a question $q$ and 0 otherwise. Let $Q$ be the requirement's questions and these other questions. The reward is the share of $Q$ that an image passes plus three equally weighted quality scores $\phi_k$ as in DiffusionNFT~\cite{zheng2025diffusionnft}, namely CLIPScore~\cite{hessel2021clipscore}, PickScore~\cite{kirstain2023pickapic} divided by 26 and HPSv2.1~\cite{wu2023hpsv2},
\begin{equation}
  R_i=\frac{1}{|Q|}\sum_{q\in Q}y_i^{q}+\sum_{k=1}^{3}\phi_k\big(x_0^{(i)}\big).
  \label{eq:reward}
\end{equation}

A group is zero-success when none of its $N$ images satisfies the requirement it is drawn for. To observe enough such groups during training, we collect the requirements of each prompt that the base model fails. We draw four images of every prompt from the base model with the 10-step sampler that draws the training groups and score them with the judge (\cref{app:data}). We call a requirement that none of the four images satisfies a \emph{zero-success requirement}. We use 1,196 zero-success requirements on 1,138 prompts. We hold out 200 prompts with one requirement each for evaluation and train on the other 996 requirements (\cref{app:data}). Training uses DiffusionNFT (\cref{sec:prelim}). Each step draws 48 training requirements and renders $N=24$ unguided images of each one's prompt. Each such group is one \emph{draw} of its requirement.

\paragraph{No Learning Signal.}
A question $q$ of the failed requirement that no image passes (\cref{fig:teaser}, panel 1) adds zero to every $R_i$ in \cref{eq:reward} and cancels in the advantage $A_i$ and the optimality probability $r_i$ of \cref{eq:nft}. The other questions and the quality scores still vary across the images, and the group updates the policy as usual, with no term that depends on $q$. DAPO~\cite{yu2025dapo} discards a group whose samples all receive the same reward, but discarding a zero-success group would not produce an image that satisfies the failed requirement. Other methods normalize each reward term separately~\cite{xue2025dancegrpo,liu2026gdpo}, but normalizing each question would not restore the signal either, because the failed question has zero variance within the group.

\paragraph{Frequency and Persistence.}
To measure how often a requirement is zero-success, we form a small group of four base-model images for each of the 1,138 prompts. Among the 21,150 requirements of these prompts, 16.1\% are zero-success in these small groups. By type, this share ranges from 52.3\% for \emph{text} to 8.0\% for the \emph{other} type (\cref{fig:motivation}a). To test whether a larger group and training remove these failures, we train DiffusionNFT on the 996 training requirements. We follow the 816 requirements drawn at least five times, grouped by the number of satisfying images at the first draw (\cref{fig:motivation}b). Even with 24 images per group, 77 of them are zero-success at their first draw. For the 604 with at least four satisfying images at the first draw, the share of satisfying images rises from 54\% to 69\% by the fifth draw. The 135 requirements with one to three satisfying images gain 14 percentage points (pp). For the 77 that are zero-success at the first draw, it rises only from 0\% to 4\%, and 60\% of them are zero-success again at the fifth draw. Training therefore improves the requirements that already have satisfying images but leaves the zero-success ones close to zero.

\paragraph{Guided Sampling.}
A requirement may be zero-success because the model cannot render it or because the unguided sampler rarely does. To separate the two, we use contrastive guidance (\cref{eq:contrast}) to push sampling away from a partner $\ctwo$ that differs from $\cone$ only in the failed requirement. The edit that reverses a requirement depends on its prompt, because the new content must not contradict the rest of the scene. We therefore give the same Qwen3.5-27B two text inputs, the prompt $\cone$ and the question of the failed requirement (\cref{app:prompts}). The model reads both inputs and chooses one of four kinds of edit (swapping an attribute, swapping an object, reversing a relation or changing a count; \cref{fig:motivation}c). It then rewrites one span of $\cone$ to produce $\ctwo$ and leaves the rest of $\cone$ unchanged. To keep only consistent partners, the model checks each one for three defects: a contradiction inside $\ctwo$, old content that still appears in $\ctwo$ and a partner's question that does not ask about the new content. We use only the requirements whose partners pass all three checks.

With these partners, we draw four new images for each of the 200 held-out requirements from the same base weights with three 40-step samplers: no guidance, CFG (\cref{eq:cfg} with $s=4.5$ as in~\cite{yu2025smartgrpo}) and contrastive guidance (\cref{eq:contrast} with $s=w=4.5$). Without guidance, 5.9\% of all 800 images satisfy their requirement (pass@1; \cref{fig:motivation}d). At least one of the four images does so for 19.5\% of the 200 requirements (pass@4). CFG raises pass@1 to 36.2\% and pass@4 to 60.0\%, and contrastive guidance raises them to 45.6\% and 69.0\%. The keep rate also rises, from 80.5\% to 93.4\% with CFG and 92.0\% with contrastive guidance. For most of these 200 requirements, the base weights can therefore render a satisfying image, and only the unguided sampler rarely draws one. \Cref{sec:method} turns the contrastive guidance into a source of training images.

\section{Method}
\label{sec:method}

\begin{figure}[t]
  \centering
  \setlength{\abovecaptionskip}{\dimexpr\abovecaptionskip-7.0pt\relax}
  \includegraphics[width=\linewidth]{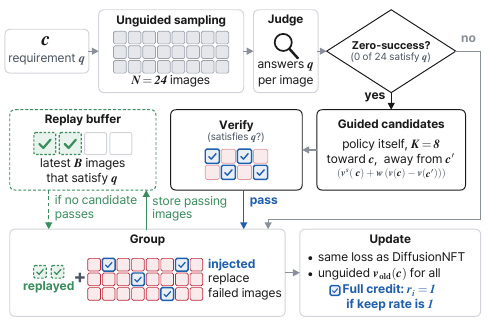}
  \caption{\textbf{One Training Step of \method.} If no unguided image of $\cone$ satisfies the requirement, the judge verifies $K$ candidates drawn with $\ctwo$ as the negative prompt. Satisfying candidates replace failed images. If none satisfies it, images from the replay buffer replace them. Black borders mark candidate injection.}
  \label{fig:method}
\end{figure}

We propose Counterfactual First-Success Injection (\method), which draws training images for zero-success groups from the policy itself with guided sampling. When a group is zero-success, \method draws a few candidates with contrastive guidance toward the failed requirement, retains those that the judge verifies and trains on them with DiffusionNFT (\cref{sec:sampler}). It also replays them and gives full credit to those that satisfy every other requirement (\cref{sec:weight}). The DiffusionNFT loss itself stays unchanged, so \method changes only the group (\cref{fig:method}).

\begin{figure*}[t]
  \centering
  \setlength{\abovecaptionskip}{\dimexpr\abovecaptionskip-6.3pt\relax}
  \includegraphics[width=\textwidth]{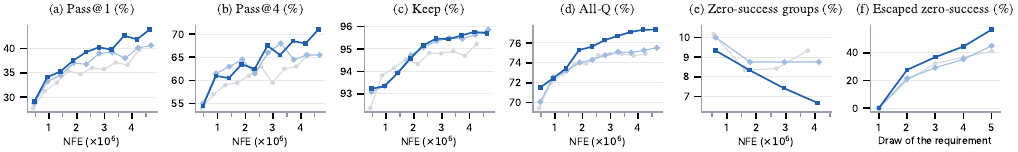}
  \caption{\textbf{Held-Out Scores and Zero-Success Groups during Training.} (a)--(d)~Held-out pass@1, pass@4, keep and All-Q. (e)~Share of training groups with no satisfying unguided image, per quarter of training. (f)~Share of training requirements with no satisfying image at their first draw that have had one by each draw. Only policy images count, and 51 of the 65 requirements reach a fifth draw. NFE counts training forward passes with candidates. \textcolor{fignftgrey}{Grey}, \textcolor{figinjgreen}{light blue} and \textcolor{figcofired}{blue} lines are DiffusionNFT, DiffusionNFT + contrastive injection and \method.}
  \label{fig:main}
\end{figure*}

\subsection{Candidate Injection}
\label{sec:sampler}
\method draws candidates from the sampling policy with contrastive guidance (\cref{eq:contrast}; \cref{fig:teaser}, panel 2). Its negative prompt is the partner $\ctwo$, which forms a minimal pair with $\cone$~\cite{gandikota2023conceptsliders}. The difference $v(\cone)-v(\ctwo)$ can thus cancel most of their shared content and reflect mainly the failed requirement. We use $s=w=4.5$ as in \cref{sec:dead}. A larger $w$ raises the pass rate of the candidates but lowers their image quality (\cref{app:sampler}). Since the DiffusionNFT term of an image does not depend on the solver (\cref{sec:prelim}), the candidates can be drawn in 40 steps, as in evaluation, rather than the 10 steps of the training groups. \Cref{sec:ablation} compares the two step counts. Although the 40-step candidates take longer to draw, \method draws them only while a requirement still forms zero-success groups.

\label{sec:inject}
After the judge scores the $N$ unguided images of a group, \method checks whether any of them satisfies the requirement. If none does, it samples $K$ candidates with contrastive guidance. The judge scores them with the same questions as the unguided images (\cref{sec:dead}). Every candidate that satisfies the requirement replaces a randomly chosen image of the group. The group thus still has $N$ images and the same reward definition. We call these candidates \emph{injected} images. A larger $K$ gives more zero-success groups a satisfying candidate, but the compute grows in proportion to $K$. We therefore use a moderate $K=8$ (\cref{tab:ablation} varies $K$).

\label{sec:injloss}
To exclude the guidance from the loss, injected images use the unguided velocity $\vold(\cone)$ of the sampling policy in \cref{eq:nft} like the other images. If an injected image used the guided velocity that produced it instead, its optimum in \cref{eq:target} would gain a guidance term with a weight of $2(1-r_i)$, as in guidance distillation~\cite{meng2022guidancedistill} (\cref{app:side}). The model would then learn the guidance that drew the candidates, not only their content. Strong guidance is known to oversaturate images~\cite{saharia2022imagen,sadat2025apg}. As a result, the guided velocity oversaturates the generated images (\cref{tab:ablation}). With the unguided $\vold$, the optimum of an injected image contains its content but not the guidance that drew it. Guidance therefore only draws the candidates. At inference, the model samples from $\cone$ alone without guidance.

\subsection{Full Credit and Replay}
\label{sec:weight}
To make the policy learn from injected images, we add two rules: full credit and a replay. The questions of the requirement that an injected image satisfies are among about 10 questions that the reward scores on average (\cref{app:data}). An injected image thus scores only about 0.15 above its group mean in \cref{eq:reward}. The optimality probability $r_i$ exceeds one half only as far as the reward exceeds the group mean. When injected images use this ordinary $r_i$, it averages 0.56. Such an image moves the optimum of \cref{eq:target} from $\vold$ toward its flow-matching target $v^{(i)}$ only by the small fraction $2r_i-1$. However, the optimality probability only estimates from the advantage whether an image belongs to the positive subset. For an injected image, the judge has already verified that it satisfies the requirement. When its keep rate is also one, it gains the requirement without failing any question that the base model already passes. We therefore give such an image \emph{full credit} by setting $r_i=1$. The weight $1-r_i$ of its negative term in \cref{eq:nft} is then zero. The image is thus trained with the plain flow-matching loss. In the \method run of \cref{sec:exp}, 64\% of the injected images meet this condition. The rest use their ordinary $r_i$.

To reuse these verified successes, \method maintains a \emph{replay buffer}. For each requirement, the buffer stores the $B=4$ most recent images that satisfied it, from the policy or the guided sampler. If the requirement forms a zero-success group again and no candidate satisfies it, the stored images replace images of the group as injected candidates do. The same rule for $r_i$ applies to them.

\section{Experiments}
\label{sec:exp}

\begin{table*}[t]
  \centering
  \scriptsize
  \setlength{\tabcolsep}{3pt}
  \caption{\textbf{Main Results.} The top three rows sample from the base weights at inference, and the bottom three are trained models that sample from $\cone$ alone without guidance. Among trained rows, \textbf{bold} is the highest and \underline{underlined} the second highest. $^{*}$: the 95\% interval of the paired difference from DiffusionNFT excludes zero (not computed for the reward models). Pass@1, pass@4, keep and All-Q are in \%. GenEval and Arena-T2I Hard range from 0 to 1 and DPG-Bench from 0 to 100. PickScore is the raw score. --: not applicable.}
  \label{tab:main}
  \begin{tabular}{lccccccc ccc}
    \toprule
    \multicolumn{1}{c}{\multirow{3}{*}[-4.6pt]{Model}} & \multicolumn{7}{c}{Held-out prompts} & \multicolumn{3}{c}{\multirow{2}{*}[-2.5pt]{External}} \\
    \cmidrule(lr){2-8}
    & \multicolumn{4}{c}{Judge} & \multicolumn{3}{c}{Reward models} & & & \\
    \cmidrule(lr){2-5} \cmidrule(lr){6-8} \cmidrule(lr){9-11}
    & Pass@1 & Pass@4 & Keep & All-Q & CLIPScore & PickScore & HPSv2.1 & GenEval & DPG-Bench & Arena-T2I Hard \\
    \midrule
    Base, unguided & 5.9 & 19.5 & 80.5 & 51.7 & 0.243 & 19.13 & 0.188 & 0.276 & 64.8 & 0.201 \\
    Base + CFG & 36.2 & 60.0 & 93.4 & 72.9 & 0.289 & 20.83 & 0.292 & 0.669 & 83.7 & 0.346 \\
    Base + contrastive guidance (needs $\ctwo$) & 45.6 & 69.0 & 92.0 & 72.8 & 0.289 & 20.73 & 0.291 & -- & -- & -- \\
    \midrule
    DiffusionNFT & 39.8 & \underline{65.5} & 95.2 & 74.9 & 0.281 & \underline{21.29} & 0.301 & 0.611 & 81.9 & 0.345 \\
    DiffusionNFT + contrastive injection & \underline{40.6} & \underline{65.5} & \textbf{95.9} & \underline{75.5} & \underline{0.282} & \textbf{21.39} & \textbf{0.307} & \underline{0.627} & \underline{82.5}\rlap{$^{*}$} & \underline{0.364}\rlap{$^{*}$} \\
    \textbf{\quad + Full credit + replay: \method{} (Ours)} & \textbf{43.9}\rlap{$^{*}$} & \textbf{71.0} & \underline{95.7} & \textbf{77.3}\rlap{$^{*}$} & \textbf{0.285} & 21.15 & \underline{0.303} & \textbf{0.638}\rlap{$^{*}$} & \textbf{83.5}\rlap{$^{*}$} & \textbf{0.386}\rlap{$^{*}$} \\
    \bottomrule
  \end{tabular}
\end{table*}

\begin{figure*}[!t]
  \centering
  \setlength{\abovecaptionskip}{\dimexpr\abovecaptionskip-3.0pt\relax}
  \includegraphics[width=\textwidth]{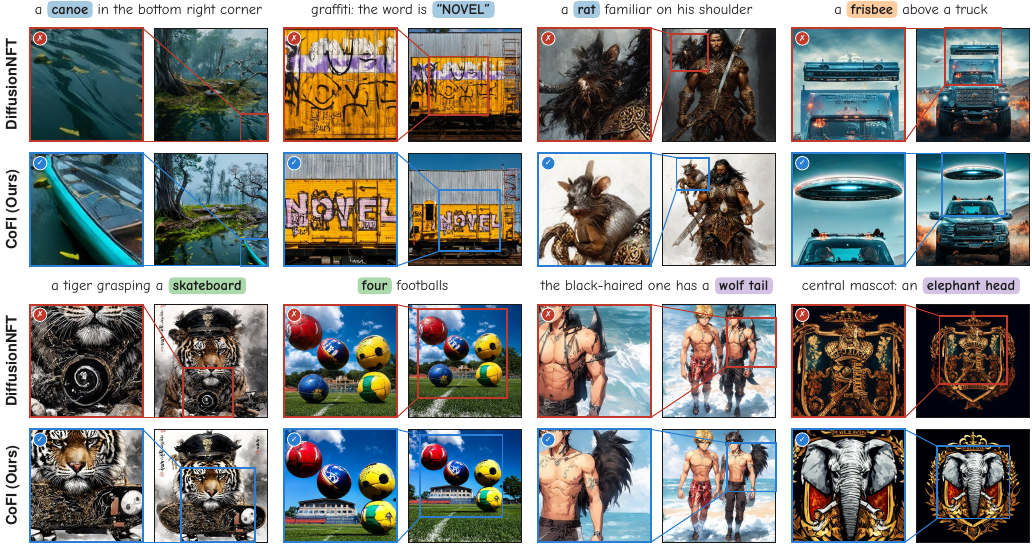}
  \caption{\textbf{Images of DiffusionNFT and \method at the Same Seed.} Each pair tests the requirement in its header, with key words on a tag. Tag colors mark the source: held-out (\textcolor{tabblue}{blue}), GenEval (\textcolor{taborange}{orange}), DPG-Bench (\textcolor{tabgreen}{green}) or Arena-T2I Hard (\textcolor{tabpurple}{purple}). The left image enlarges the box in the right one. Red frames fail the requirement and blue frames satisfy it. Both models sample from $\cone$ alone without guidance.}
  \label{fig:heldout}
\end{figure*}

\subsection{Setup}
\label{sec:setup}

\paragraph{Training and Held-Out Requirements.}
All models are trained on the 996 training requirements of \cref{sec:dead}. We evaluate them on the 200 held-out requirements, which share no prompt with training. We choose held-out requirements that are zero-success with both the 10-step sampler of the training groups and the 40-step evaluation sampler, at seeds that the evaluation does not reuse.

\paragraph{Shared Settings.}
For all trained models, we update a rank-32 LoRA with the Stable Diffusion 3.5 Medium settings of DiffusionNFT~\cite{zheng2025diffusionnft} and vary only how zero-success groups are handled. We evaluate them with the 40-step evaluation sampler at four seeds without guidance. With the judge of \cref{sec:dead}, we measure four rates on the held-out requirements. \emph{Pass@1} is the share of held-out images that satisfy their requirement. \emph{Pass@4} is the share of held-out requirements that at least one of four images satisfies. \emph{Keep} is the mean keep rate of the held-out images. \emph{All-Q} is the mean share of all questions of $\cone$ that a held-out image passes. We also score these images with CLIPScore, PickScore and HPSv2.1. To test whether the gain holds beyond our prompt pool, we evaluate on three external benchmarks of increasing prompt length: GenEval~\cite{ghosh2023geneval} (mean 8 words), DPG-Bench~\cite{hu2024ella} (mean 67 words) and Arena-T2I Hard~\cite{ban2026arenat2ihard} (mean 368 words). In all comparisons, we say that two runs \emph{differ} only when the 95\% paired bootstrap interval of their difference excludes zero (\cref{app:bootstrap}).

\paragraph{Compared Models.}
\Cref{tab:main} compares \method with trained baselines and with three rows that sample from the base weights: without guidance, with CFG ($s=4.5$) and with contrastive guidance, which needs $\ctwo$ at test time. \emph{DiffusionNFT + contrastive injection} adds the injection of \cref{sec:sampler} alone, with the ordinary $r_i$ and no replay. \emph{\method} adds full credit and the replay of \cref{sec:weight}.

\subsection{Main Results}
\label{sec:main}

To test whether \method learns zero-success requirements, we compare it with DiffusionNFT on the held-out requirements. After training, 43.9\% of the images that \method draws from $\cone$ alone satisfy their requirement, compared with 39.8\% for DiffusionNFT (\cref{tab:main}; images in \cref{fig:heldout}). Plotted against the number of network function evaluations (NFE), which includes the compute of the candidates, \method is above DiffusionNFT at every evaluation point during training (\cref{fig:main}a). Pass@4 is 71.0\% for \method and 65.5\% for DiffusionNFT (\cref{tab:main}), that is, fewer held-out requirements have no satisfying image among the four that \method draws. The keep rate on the other questions stays at the level of DiffusionNFT (95.7\% vs.\ 95.2\%; \cref{tab:main}). Over all questions of $\cone$, \method's images pass 77.3\% on average, compared with 74.9\% for DiffusionNFT (All-Q; \cref{tab:main}). Without full credit and the replay, injection alone reaches 40.6\% on pass@1, at the level of DiffusionNFT.

On the three external benchmarks, \method is above DiffusionNFT by 0.027 on GenEval, 1.6 on DPG-Bench and 0.041 on Arena-T2I Hard (\cref{tab:main}). Inference-time guidance on the base weights scores higher in some columns: contrastive guidance reaches 45.6\% on held-out pass@1 and CFG reaches 0.669 on GenEval. However, contrastive guidance costs three network passes per step and CFG two. Contrastive guidance also needs $\ctwo$ at test time. In contrast, \method samples from $\cone$ alone in one pass per step. It remains above the base model with CFG on all four judge metrics and Arena-T2I Hard.

\subsection{Zero-Success Groups during Training}
\label{sec:why}

Without full credit and the replay (\cref{sec:weight}), the ordinary $r_i$ of injected images averages only 0.56. We therefore test whether they make the policy itself satisfy the requirement more often, counting only the images that the policy draws. Under injection alone, the share of zero-success training groups stays at 9.1\%, as under DiffusionNFT (\cref{fig:main}e).

Under \method, the share of zero-success training groups is lower, 8.0\% against 9.1\% for DiffusionNFT, with the largest gap in the last quarter of training (\cref{fig:main}e). In the next draw after an injection, \method's own images satisfy the requirement 5.5~pp more often than those of DiffusionNFT, and the two differ. In addition, 57\% of the training requirements---those that are zero-success at their first draw in all three runs---have escaped zero-success by the fifth draw, more than under either run (\cref{fig:main}f). With full credit and the replay, zero-success groups thus become rarer and end sooner than under DiffusionNFT and injection alone, without counting injected or replayed images.

\subsection{Ablations}
\label{sec:ablation}

\begin{table}[t]
  \centering
  \scriptsize
  \setlength{\tabcolsep}{0pt}
  \caption{\textbf{Ablations.} Pass@1, pass@4, keep and All-Q are in~\%. Injection alone uses neither full credit nor replay, and a minus sign removes one rule of \cref{sec:weight}. Half-strength contrast uses $w=2.25$ instead of 4.5. The $v_{g}$ row trains injected images on the guided velocity that drew them (\cref{app:side}). $\Delta$Saturation: mean HSV saturation minus that of DiffusionNFT (0.397). \textbf{Bold}, \underline{underline}: highest and second highest in the first four columns. $^{*}$ ($^{\dagger}$): 95\% paired interval from DiffusionNFT above (below) zero.}
  \label{tab:ablation}
  \begin{tabular*}{\linewidth}{@{\extracolsep{\fill}}lccccc|cc}
    \toprule
    & Pass@1 & Pass@4 & Keep & All-Q && $\Delta$Saturation \\
    \midrule
    DiffusionNFT & 39.8 & 65.5 & 95.2 & 74.9 && -- \\
    \midrule
    \multicolumn{6}{@{}l|}{\textit{Injection alone (40-step contrastive)}} & \\
    \quad $K=2$ & 38.9 & 66.5 & 95.5 & 75.7 && $-$0.018 \\
    \quad $K=4$ & 38.5 & 66.0 & 95.4 & 75.4 && $-$0.002 \\
    \quad $K=8$ & 40.6 & 65.5 & \textbf{95.9} & 75.5 && 0.000 \\
    \qquad Guided $v_{g}$ & 39.5 & 60.5 & 92.6\rlap{$^{\dagger}$} & 73.4\rlap{$^{\dagger}$} && $+$0.122 \\
    \midrule
    \textbf{\method{} (Ours)} & \textbf{43.9}\rlap{$^{*}$} & \textbf{71.0} & \underline{95.7} & \textbf{77.3}\rlap{$^{*}$} && $+$0.020 \\
    \quad $-$ Replay (full credit only) & 41.5 & 68.0 & 94.9 & 76.2\rlap{$^{*}$} && $+$0.015 \\
    \quad $-$ Full credit (replay only) & 39.0 & 63.5 & 95.0 & 75.0 && $-$0.006 \\
    \quad Half-strength contrast & 38.8 & 61.0 & 95.5 & \underline{76.4}\rlap{$^{*}$} && $+$0.012 \\
    \quad CFG candidates & \underline{42.6} & \underline{70.5}\rlap{$^{*}$} & 95.6 & 76.1\rlap{$^{*}$} && $-$0.006 \\
    \quad 10-step candidates & 41.5 & 67.5 & 95.1 & 75.5 && $+$0.030 \\
    \bottomrule
  \end{tabular*}
\end{table}

The first three rows with injection alone in \cref{tab:ablation} raise $K$ from 2 to 8, but none of them differs from DiffusionNFT on any held-out metric. Within this range of $K$, more candidates alone are therefore not enough to raise held-out pass@1. The row below them uses the guided velocity for the injected images of $K=8$. As noted in \cref{sec:injloss}, this oversaturates the generated images ($+0.122$) and lowers keep and All-Q below DiffusionNFT. The two rows below \method remove one rule each. With full credit alone, held-out pass@1 is 41.5\%, between DiffusionNFT and \method, and its intervals against both include zero. With the replay alone, it stays at the level of DiffusionNFT (39.0\%). Only with both rules does the interval against DiffusionNFT exclude zero. The half-strength row halves the contrastive weight of \method to $w=2.25$. Its held-out pass@1 is 38.8\%, 5.1 pp below \method. The last two rows replace only the candidate sampler of \cref{sec:sampler}. With CFG candidates, which drop the partner $\ctwo$, held-out pass@1 reaches 42.6\% between DiffusionNFT and \method. Only pass@4 differs from DiffusionNFT. With contrastive candidates drawn in the 10 steps of the training groups instead of 40, no held-out metric differs from DiffusionNFT.

\subsection{Additional Evaluators}
\label{sec:analysis}

\begin{table}[t]
  \centering
  \scriptsize
  \setlength{\tabcolsep}{2pt}
  \caption{\textbf{Two Judges and a Reward Model.} Judge metrics are in \%. Qwen3.5-27B is the training judge. Base: unguided. ImageReward: higher is better. \textbf{Bold}: highest in each column.}
  \label{tab:judge2main}
  \resizebox{\linewidth}{!}{%
  \begin{tabular}{@{}lccccccccc@{}}
    \toprule
    & \multicolumn{4}{c}{Qwen3.5-27B} & \multicolumn{4}{c}{Gemini-3-flash-preview} & ImageReward \\
    \cmidrule(lr){2-5} \cmidrule(lr){6-9} \cmidrule(lr){10-10}
    & Pass@1 & Pass@4 & Keep & All-Q & Pass@1 & Pass@4 & Keep & All-Q & Score \\
    \midrule
    Base & 5.9 & 19.5 & 80.5 & 51.7 & 18.7 & 41.4 & 76.8 & 51.9 & $-0.700$ \\
    DiffusionNFT & 39.8 & 65.5 & 95.2 & 74.9 & 47.2 & 73.7 & 92.9 & 74.3 & 0.857 \\
    \textbf{\method{} (Ours)} & \textbf{43.9} & \textbf{71.0} & \textbf{95.7} & \textbf{77.3} & \textbf{48.0} & \textbf{75.8} & \textbf{93.3} & \textbf{75.8} & \textbf{0.910} \\
    \bottomrule
  \end{tabular}%
  }
\end{table}

To check the gain with other evaluators, we rescore the held-out images of the base model, DiffusionNFT and \method with another judge and the same judging prompt (\cref{tab:judge2main}). We use Gemini-3-flash-preview, the judge of the Arena-T2I Hard leaderboard~\cite{ban2026arenat2ihard}. In this rescoring, it agrees with Qwen3.5-27B on 82 to 89\% of the questions and reproduces the gain of DiffusionNFT over the base model ($+28.5$ pp). With this judge, \method is still above DiffusionNFT on every metric. We also score the same images with ImageReward~\cite{xu2023imagereward}, a reward model that none of our runs optimized. Its score rises in the same order, from the base model to DiffusionNFT and from DiffusionNFT to \method.

To check the training judge itself, seventeen raters answer the requirement's question for 100 candidate images from training without seeing the judge's answer. When the judge says that an image satisfies the requirement, the raters agree for 78.3\% of these images. For the candidates that \method injects into its training groups, they agree for 81.4\%.

\section{Conclusion}
\label{sec:conclusion}

Group-relative RL gives no learning signal to a requirement in a zero-success group, where no image satisfies it. Guidance away from a counterfactual partner, however, often produces a first success for such a requirement. \method injects judge-verified successes into zero-success groups and replays them, giving full credit to those that satisfy every other requirement. Sampling from $\cone$ alone without guidance, the trained model satisfies held-out requirements in 43.9\% of its images (39.8\% for DiffusionNFT). Over all questions of $\cone$, its images pass 77.3\% on average (74.9\% for DiffusionNFT). It also scores higher than DiffusionNFT on GenEval, DPG-Bench and Arena-T2I Hard at 1.09 times the cost, with similar image quality. A zero-success group can therefore receive a learning signal from a first success drawn with the model's own weights.

\paragraph{Discussion and Future Work.}
Requirement types vary in how often they are zero-success (\cref{fig:motivation}a) and in the share of candidates that satisfy them, about 20\% for material and style but about 6\% for existence, the most common type (\cref{app:sampler}). One reason may lie in the partner edit itself, since most types leave few choices, such as another color or another number. In contrast, an existence edit replaces the whole object, and many substitutes may fit the scene. For example, for a nautilus in the sea, the language model may suggest a seahorse or a crab. As a result, its partner may not be the one that the image model separates best. Adjusting the edit instruction and guidance scale per type is a promising direction for future work. The partner check of \cref{sec:dead} could also be extended, for example with a regeneration rule for each defect type or with partners written by people.

{
    \small
    \bibliographystyle{ieeenat_fullname}
    \bibliography{main}
}

\clearpage
\setcounter{page}{1}
\maketitlesupplementary
\appendix
\renewcommand{\thesection}{S\arabic{section}}\renewcommand{\theHsection}{S\arabic{section}}
\renewcommand{\thetable}{S\arabic{table}}\renewcommand{\theHtable}{S\arabic{table}}\setcounter{table}{0}
\renewcommand{\thefigure}{S\arabic{figure}}\renewcommand{\theHfigure}{S\arabic{figure}}\setcounter{figure}{0}
\renewcommand{\thelstlisting}{S\arabic{lstlisting}}\renewcommand{\theequation}{S\arabic{equation}}\renewcommand{\theHequation}{S\arabic{equation}}\setcounter{equation}{0}
\etocdepthtag.toc{appendixmatter}
\etocsettagdepth{mainmatter}{none}
\etocsettagdepth{appendixmatter}{section}
\etocsettocstyle{\noindent\textbf{Contents}\par\smallskip}{\medskip}
\makeatletter\def\cvprsect#1{\cvprsection[#1]{\texorpdfstring{\hskip -1em.~}{}#1}}\makeatother
\etocsetstyle{section}{}{}{\noindent\etoclink{{\color{black}\makebox[2.4em][l]{\etocthenumber}\etocthename\nobreak\leaders\hbox to .6em{\hss$\cdot$\hss}\hfill\nobreak}\etocthepage}\par}{}
\tableofcontents
\suppressfloats[t]

\section{Data Construction and Split}
\begin{figure}[!tp]
  \centering
  \setlength{\abovecaptionskip}{\dimexpr\abovecaptionskip-6pt\relax}
  \includegraphics[width=\linewidth]{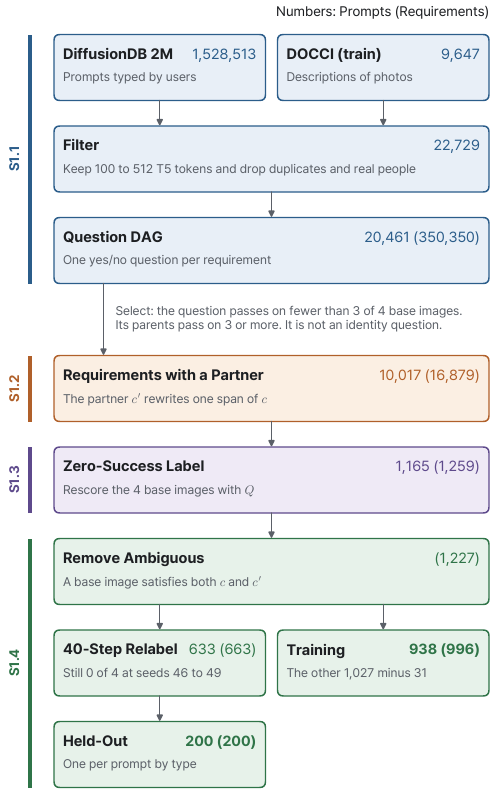}
  \caption{\textbf{Construction of the Requirements.} Each box is one stage, with the prompts that remain and the requirements in parentheses. The vertical bars at left give the subsection of each stage. Bold numbers are the training and held-out sets.}
  \label{fig:pipeline}
  \vspace{14pt}
  \setlength{\abovecaptionskip}{\dimexpr\abovecaptionskip-4pt\relax}
  \includegraphics[width=\linewidth]{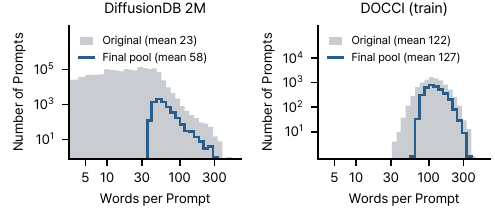}
  \caption{\textbf{Prompt Length by Source.} Number of prompts per word count for the original source (gray) and for the prompts of the final pool (blue). The legend gives the mean words per prompt.}
  \label{fig:sources}
\end{figure}

\renewcommand{\floatpagefraction}{0.9}
\label{app:data}
\Cref{fig:pipeline} summarizes how we build the 996 training and 200 held-out requirements of \cref{sec:dead}. Each subsection below describes the stages that one vertical bar at the left of the figure spans.

\subsection{Prompts and Questions}
\label{app:data_prompts}
\Cref{sec:dead} needs long prompts, because a long prompt holds many requirements that one image can fail. We take them from two sources whose length distributions differ (\cref{fig:sources}). DiffusionDB~2M~\cite{wang2022diffusiondb} holds 1,528,513 distinct prompts that users typed into Stable Diffusion, including long and detailed requests. DOCCI~\cite{onoe2024docci} holds 9,647 training descriptions that annotators wrote while looking at photographs. Because each description records a real scene, its objects, attributes, positions and counts are consistent with one another. These descriptions add requirements on spatial relations, counting and text rendering to the prompts of DiffusionDB.

\begin{figure}[t]
  \centering
  \setlength{\abovecaptionskip}{\dimexpr\abovecaptionskip-6pt\relax}
  \includegraphics[width=\linewidth]{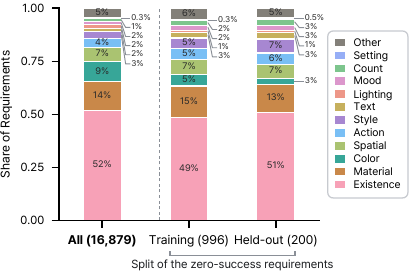}
  \caption{\textbf{Requirements by Type.} Share of each type among all 16,879 requirements with a partner (All), the 996 training requirements and the 200 held-out requirements. The bracket marks the two sets drawn from the 1,227 zero-success requirements (\cref{app:data_split}). Segments stack in the order of the legend, with the type other at the top of each bar.}
  \label{fig:types}
\end{figure}

A rule-based filter keeps English prompts with between 100 and 512 T5 tokens. The upper bound is the T5 input limit of SD3.5 Medium. It removes exact and near duplicates within the pool and against the prompts of the evaluation benchmarks of \cref{sec:setup} (Arena-T2I Hard and DPG-Bench). The filter keeps 25,468 prompts, 17,226 from DiffusionDB and 8,242 from DOCCI. The judge model (\cref{app:judge}) then removes 2,739 prompts that name a real person, such as a description of \emph{a marble statue of Julius Caesar}. This leaves 22,729 prompts. Following DSG~\cite{cho2023dsg}, we prompt a language model with the instructions of \cref{lst:dag} to write one yes/no question per requirement with its parent questions. Its output parses for 22,032 prompts. For example, \emph{Are the floor tiles dark blue?} is a child of \emph{Is the floor tiled?} Some of these questions ask whether a named person, character, brand, place or religious figure appears. We keep the 20,461 prompts with at most one such question and drop the other 1,571.

\subsection{Requirements and Partners}
\label{app:data_partners}
Each prompt of \cref{app:data_prompts} now has a question DAG. Each question in it is one requirement of the prompt (\cref{sec:dead}). Because \cref{sec:dead} studies requirements that no image satisfies, we build partners for the requirements that the base model fails to render. We draw four unguided images of each prompt with the 10-step sampler of the training groups at seeds 42 to 45, and the judge answers every question. A requirement is selected when its question passes on fewer than three of the four images and all its parents pass on at least three. The second condition excludes questions that fail only because a parent fails.

For each selected requirement, we prompt the language model with the instructions of \cref{lst:edit} to write the partner $\ctwo$ and the partner's question. The partner uses one of the four kinds of edit of \cref{sec:dead}. Each kind names the span it rewrites: an attribute of a noun (A), the noun itself (B), a relation between two nouns (C) or a number (D). The model also rewrites each question below the requirement's question for the edit (\cref{lst:dependents}). It labels a question ambiguous when the edit leaves no clear version and clear otherwise. We drop a requirement when the edit is invalid, when fewer than two other questions remain for keep or when the partner fails the checks of \cref{lst:checks}. As a result, 16,879 requirements on 10,017 prompts receive a partner (\cref{fig:pipeline}). These prompts form the final pool, with a mean of 83 words and 18 requirements. \Cref{tab:prompt_example} follows one requirement through every call.

\begin{figure}[t]
  \centering
  \setlength{\abovecaptionskip}{\dimexpr\abovecaptionskip-6pt\relax}
  \includegraphics[width=\linewidth]{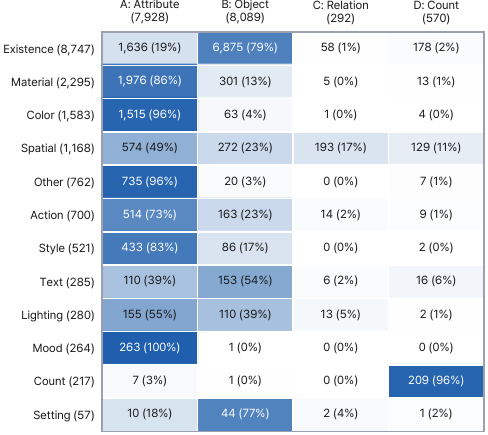}
  \caption{\textbf{Edit Kinds by Requirement Type.} Rows are the twelve requirement types and columns are the four edit kinds, each with its number of requirements in parentheses. A cell gives the number of requirements of the row's type that are edited with the column's kind and, in parentheses, its share of the row. The shade of a cell follows this share.}
  \label{fig:kind_type}
\end{figure}

We also prompt the language model to label each requirement with one of twelve types (\cref{lst:type}). We use the types to report results by type and to draw the held-out set in proportion to type. Existence requirements make up more than half of the pool (8,747 of 16,879), followed by material, color and spatial (\cref{fig:types}). The types describe what a question asks about, whereas the kinds describe how the text of the prompt is edited. One type can therefore take several kinds. Among spatial questions, \emph{front view} is rewritten as an attribute of the view, whereas \emph{above} is rewritten as a relation between two objects. \Cref{fig:kind_type} crosses the two labels. Count requirements take kind D in 96\% of cases and color requirements kind A in 96\%. In contrast, spatial requirements spread over all four kinds, with 49\% for A and 17\% for C.

\begin{figure*}[t]
  \centering
  \setlength{\abovecaptionskip}{\dimexpr\abovecaptionskip-6pt\relax}
  \includegraphics[width=\linewidth]{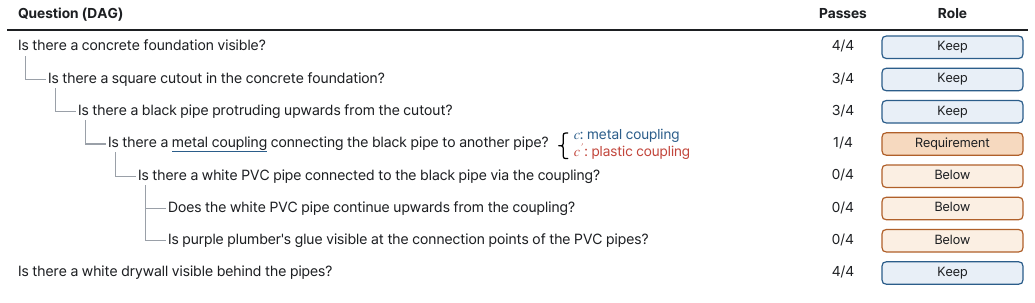}
  \caption{\textbf{Question Set $Q$ of One Held-Out Requirement.} Part of the question DAG of one prompt, with children indented under their parents. Passes: base images out of four that pass after DAG gating. Role: requirement, below it or keep question. $c$, $c'$: edited words.}
  \label{fig:dag_example}
\end{figure*}

The question set $Q$ of \cref{sec:dead} has three parts: the requirement's question, the clear questions below it and the prompt's other questions. The other questions do not depend on the requirement's question, and the base model passes them on at least three of four images. Keep is computed on them. $Q$ holds 11.1 questions on average. \Cref{fig:dag_example} shows $Q$ for one held-out requirement.

\subsection{Zero-Success Labels}
\label{app:data_labels}
\Cref{sec:dead} calls a requirement zero-success when none of four base images satisfies it, that is, passes its question and the questions below it. Selection in \cref{app:data_partners} checks only the requirement's question, whereas this definition also needs the questions below it. We therefore score the same four images again with $Q$, which holds the clear questions below it. As a result, on 1,165 prompts, 1,259 of the 16,879 requirements with a partner are zero-success (\cref{fig:pipeline}).

\subsection{Held-Out and Training Requirements}
\label{app:data_split}
The partner $\ctwo$ reverses the requirement. An image that passes both the requirement's question and the partner's question shows that the judge does not tell $\cone$ and $\ctwo$ apart. For 32 of the 1,259 zero-success requirements, at least one of the four base images passes both questions. We remove these 32 from the data, which leaves 1,227. These labels come from the 10-step sampler of the training groups (\cref{app:data_partners}). To evaluate on requirements that the base model fails under the 40-step evaluation sampler (\cref{sec:exp}), we draw four images of each requirement with this sampler at seeds 46 to 49. Of the 1,227, 663 stay zero-success.

The 200 held-out requirements come from these 663, one per prompt and in proportion to type. The training set takes the other 1,027 of the 1,227. So that the two sets share no prompt, requirement or $\cone$ text, we remove the 31 of them that share a prompt with the held-out set. This leaves 996 training requirements (\cref{fig:types}). The training set has 938 prompts with 636 DiffusionDB and 360 DOCCI requirements. The held-out set has 200 prompts with 137 and 63.

\section{Prompts of the Pipeline and the Judge}
\label{app:prompts}
\newcommand{\promptsep}[2]{\noalign{\vskip 1pt\moveright#1\vbox{\color{black!22}\hrule width #2 height 0.3pt}\vskip 1pt}}
\definecolor{lstexample}{HTML}{1F4E8C}
\lstset{moredelim=[is][\bfseries]{@@}{@@},moredelim=[is][\color{lstexample}]{!!}{!!}}
This section lists, verbatim, the prompts that we send to a language model in the five stages of the pipeline of \cref{app:data} and in the judge of \cref{sec:dead}. All of them call Qwen3.5-27B through vLLM with thinking disabled. The pipeline calls send text only. The judge call also sends the image. \Cref{tab:prompt_calls} gives the input, the output and the sampling settings of each call. \Cref{tab:prompt_templates,tab:prompt_outputs} give the user-message templates line by line and the output formats. \Cref{tab:prompt_example} follows one held-out requirement through every call. Listings~\ref{lst:dag}--\ref{lst:judge} give the system prompts verbatim. \Cref{tab:prompt_categories,tab:prompt_type_shots,tab:prompt_edit_shots} give the question types and the few-shot examples in the same words. \texttt{\{Braces\}} mark the fields that the pipeline fills. Em dashes of the originals are typeset as \texttt{--}. In the prompts, the flipped prompt is the partner $\ctwo$ and the flipped question is the partner's question. In the listings, bold marks the section headers of a prompt and \textcolor{lstexample}{blue} marks its examples. The model receives plain text.

\begin{table*}[t]
  \centering
  \scriptsize
  \setlength{\tabcolsep}{3pt}
  \caption{\textbf{Language-Model Calls.} Temp.: sampling temperature. Tokens: output token limit. Retries: further attempts after a failed call and the fallback if none succeeds. Prompt: where the system prompt (listing) and structured parts (tables) are. None: no limit is set.}
  \label{tab:prompt_calls}
  \begin{tabular}{lp{0.15\textwidth}p{0.22\textwidth}ccp{0.14\textwidth}l}
    \toprule
    Call & \raggedright Input & \raggedright Output & Temp. & Tokens & \raggedright Retries & Prompt \\
    \midrule
    Question DAG & \raggedright Prompt $\cone$ & \raggedright Yes/no questions with parent ids (JSON) & 0.2 & 6144 & \raggedright 3 & Lst.~\ref{lst:dag} \\ \rowsep
    Question type & \raggedright One question & \raggedright One of twelve types & 0.0 & 16 & \raggedright 0 (unparsed $\to$ other) & Lst.~\ref{lst:type}, Tabs.~\ref{tab:prompt_categories}, \ref{tab:prompt_type_shots} \\ \rowsep
    Partner edit & \raggedright $\cone$, failed question & \raggedright Kind, span, replacement and partner's question (JSON) & 0.3 & 1024 & \raggedright 2 (rule check) & Lst.~\ref{lst:edit}, Tab.~\ref{tab:prompt_edit_shots} \\ \rowsep
    Dependent questions & \raggedright Parent change, dependent question & \raggedright Clear with a new question, or ambiguous (JSON) & 0.2 & 200 & \raggedright 0 (unparsed $\to$ ambiguous) & Lst.~\ref{lst:dependents} \\ \rowsep
    Partner checks & \raggedright $\cone$, $\ctwo$, edit, question pairs & \raggedright Three defect flags with evidence (JSON) & 0.0 & 1200 & \raggedright 2 (JSON parse) & Lst.~\ref{lst:checks} \\ \rowsep
    Judge & \raggedright $\cone$, questions, image & \raggedright Yes, no or irrelevant per question & 0.0 & None & \raggedright 2 (call or parse) & Lst.~\ref{lst:judge} \\
    \bottomrule
  \end{tabular}
\end{table*}

\begin{table*}[t]
  \centering
  \scriptsize
  \setlength{\tabcolsep}{4pt}
  \caption{\textbf{User-Message Templates, Line by Line.} Each row is one line or block of the user message, in order; \textit{[italic brackets]} stand for the few-shot examples. \texttt{\{Braces\}} mark the fields that the pipeline fills. Filled with: what the pipeline puts there. In the partner-checks and judge templates, blank lines separate the blocks.}
  \label{tab:prompt_templates}
  \begin{tabular}{p{0.13\textwidth}p{0.40\textwidth}p{0.33\textwidth}@{}l@{}}
    \toprule
    Call & Line of the template & Filled with & \\
    \midrule
    Question DAG & \texttt{Text-to-image prompt to decompose: \{prompt\}} & \raggedright Prompt $\cone$ & \\
    \midrule
    Question type & \raggedright\textit{[Few-shot examples: ten pairs of a} \texttt{QUESTION:} \textit{line and a} \texttt{CATEGORY:} \textit{line]} & \raggedright The ten few-shot pairs of \cref{tab:prompt_type_shots}, in order & \\
    \promptsep{\dimexpr0.13\textwidth+8pt\relax}{\dimexpr0.73\textwidth+12pt\relax}
    & \texttt{QUESTION: \{question\}} & \raggedright The question to label & \\
    \promptsep{\dimexpr0.13\textwidth+8pt\relax}{\dimexpr0.73\textwidth+12pt\relax}
    & \texttt{CATEGORY:} & \raggedright Nothing; the model writes the type & \\
    \midrule
    Partner edit & \raggedright\textit{[Few-shot examples: five prompts with their failed question and expected output]} & \raggedright The five few-shot examples of \cref{tab:prompt_edit_shots} & \\
    \promptsep{\dimexpr0.13\textwidth+8pt\relax}{\dimexpr0.73\textwidth+12pt\relax}
    & \texttt{PROMPT: \{prompt\}} & \raggedright Prompt $\cone$ & \\
    \promptsep{\dimexpr0.13\textwidth+8pt\relax}{\dimexpr0.73\textwidth+12pt\relax}
    & \texttt{FAILED QUESTION: \{question\}} & \raggedright Question of the failed requirement & \\
    \promptsep{\dimexpr0.13\textwidth+8pt\relax}{\dimexpr0.73\textwidth+12pt\relax}
    & \texttt{OUTPUT:} & \raggedright Nothing; the model writes the JSON object of \cref{tab:prompt_outputs} & \\
    \midrule
    Dependent questions & \texttt{PARENT CHANGE: '\{find\}' -> '\{replace\}'} & \raggedright The edited span of $\cone$ and its replacement in $\ctwo$ & \\
    \promptsep{\dimexpr0.13\textwidth+8pt\relax}{\dimexpr0.73\textwidth+12pt\relax}
    & \texttt{DEPENDENT QUESTION: \{dependent question\}} & \raggedright A question below the edited one & \\
    \promptsep{\dimexpr0.13\textwidth+8pt\relax}{\dimexpr0.73\textwidth+12pt\relax}
    & \texttt{OUTPUT:} & \raggedright Nothing; the model writes the JSON object of \cref{tab:prompt_outputs} & \\
    \midrule
    Partner checks & \texttt{INPUT} & \raggedright Nothing & \\
    \promptsep{\dimexpr0.13\textwidth+8pt\relax}{\dimexpr0.73\textwidth+12pt\relax}
    & \texttt{ORIGINAL PROMPT: \{original prompt\}} & \raggedright Prompt $\cone$ & \\
    \promptsep{\dimexpr0.13\textwidth+8pt\relax}{\dimexpr0.73\textwidth+12pt\relax}
    & \texttt{FLIPPED PROMPT: \{flipped prompt\}} & \raggedright Partner $\ctwo$ & \\
    \promptsep{\dimexpr0.13\textwidth+8pt\relax}{\dimexpr0.73\textwidth+12pt\relax}
    & \texttt{EDIT: \{find\} -> \{replace\}} & \raggedright The edited span and its replacement & \\
    \promptsep{\dimexpr0.13\textwidth+8pt\relax}{\dimexpr0.73\textwidth+12pt\relax}
    & \texttt{QUESTIONS:\newline 1. original: "\{question 1\}"\newline \hspace*{1.5em}flipped:\hspace*{0.5em}"\{flipped question 1\}"\hspace*{1.5em}(or: (none -{}- presence removal))\newline ...} & \raggedright One numbered block per question whose expected answer the edit changes: the question of $\cone$ and the partner's question & \\
    \promptsep{\dimexpr0.13\textwidth+8pt\relax}{\dimexpr0.73\textwidth+12pt\relax}
    & \texttt{OUTPUT:} & \raggedright Nothing; the model writes the JSON object of \cref{tab:prompt_outputs} & \\
    \midrule
    Judge & \texttt{Original prompt: \{prompt\}} & \raggedright Prompt $\cone$ & \\
    \promptsep{\dimexpr0.13\textwidth+8pt\relax}{\dimexpr0.73\textwidth+12pt\relax}
    & \texttt{Questions:\newline Q1. \{question 1\}\newline ...} & \raggedright The requirement's questions, numbered & \\
    \promptsep{\dimexpr0.13\textwidth+8pt\relax}{\dimexpr0.73\textwidth+12pt\relax}
    & \texttt{Return exactly \{N\} lines, one per question, in this format: Q1: yes} & \raggedright $N$: the number of questions & \\
    \bottomrule
  \end{tabular}
\end{table*}

\begin{table*}[p]
  \centering
  \scriptsize
  \setlength{\tabcolsep}{4pt}
  \caption{\textbf{Output Formats.} The output fields that each system prompt defines. Value: the value or description that the prompt gives for the field. The judge row gives its three answers.}
  \label{tab:prompt_outputs}
  \begin{tabular}{p{0.13\textwidth}p{0.24\textwidth}p{0.53\textwidth}@{}l@{}}
    \toprule
    Call & Field & Value & \\
    \midrule
    Question DAG & \texttt{"id"} & \raggedright\texttt{integer starting from 0} & \\
    \promptsep{\dimexpr0.13\textwidth+8pt\relax}{\dimexpr0.77\textwidth+12pt\relax}
    & \texttt{"question"} & \raggedright\texttt{the yes/no question string} & \\
    \promptsep{\dimexpr0.13\textwidth+8pt\relax}{\dimexpr0.77\textwidth+12pt\relax}
    & \texttt{"depends\_on"} & \raggedright\texttt{list of integer ids that this question depends on (empty for root)} & \\
    \midrule
    Partner edit & \texttt{"decision"} & \raggedright\texttt{"flip" | "skip"} & \\
    \promptsep{\dimexpr0.13\textwidth+8pt\relax}{\dimexpr0.77\textwidth+12pt\relax}
    & \texttt{"kind"} & \raggedright\texttt{"A" | "B" | "C" | "D"} & \\
    \promptsep{\dimexpr0.13\textwidth+8pt\relax}{\dimexpr0.77\textwidth+12pt\relax}
    & \texttt{"find"}, \texttt{"replace"}, \texttt{"noun"}, \texttt{"reason"} & \raggedright\texttt{"..."} & \\
    \promptsep{\dimexpr0.13\textwidth+8pt\relax}{\dimexpr0.77\textwidth+12pt\relax}
    & \texttt{"question\_flip"} & \raggedright\texttt{"..." | null} & \\
    \promptsep{\dimexpr0.13\textwidth+8pt\relax}{\dimexpr0.77\textwidth+12pt\relax}
    & & \raggedright\texttt{For "skip", give find/replace/noun/question\_flip as null and explain in reason.} & \\
    \midrule
    Dependent questions & \texttt{"decision"} & \raggedright\texttt{"clear"|"ambiguous"} & \\
    \promptsep{\dimexpr0.13\textwidth+8pt\relax}{\dimexpr0.77\textwidth+12pt\relax}
    & \texttt{"question\_flip"} & \raggedright\texttt{"..."|null} & \\
    \midrule
    Partner checks & \texttt{"flip\_contradiction"}: \texttt{"defect"} & \raggedright\texttt{true or false} & \\
    \promptsep{\dimexpr0.13\textwidth+8pt\relax}{\dimexpr0.77\textwidth+12pt\relax}
    & \hspace*{1em}\texttt{"evidence"} & \raggedright\texttt{"shortest verbatim quote(s) from the flipped prompt that conflict with the inserted content, else empty string"} & \\
    \promptsep{\dimexpr0.13\textwidth+8pt\relax}{\dimexpr0.77\textwidth+12pt\relax}
    & \hspace*{1em}\texttt{"reason"} & \raggedright\texttt{"one short sentence"} & \\
    \promptsep{\dimexpr0.13\textwidth+8pt\relax}{\dimexpr0.77\textwidth+12pt\relax}
    & \texttt{"survivor"}: \texttt{"defect"} & \raggedright\texttt{true or false} & \\
    \promptsep{\dimexpr0.13\textwidth+8pt\relax}{\dimexpr0.77\textwidth+12pt\relax}
    & \hspace*{1em}\texttt{"evidence"} & \raggedright\texttt{"verbatim quote of the surviving old content, else empty string"} & \\
    \promptsep{\dimexpr0.13\textwidth+8pt\relax}{\dimexpr0.77\textwidth+12pt\relax}
    & \hspace*{1em}\texttt{"reason"} & \raggedright\texttt{"one short sentence"} & \\
    \promptsep{\dimexpr0.13\textwidth+8pt\relax}{\dimexpr0.77\textwidth+12pt\relax}
    & \texttt{"question\_not\_flipped"}: & & \\
    \promptsep{\dimexpr0.13\textwidth+8pt\relax}{\dimexpr0.77\textwidth+12pt\relax}
    & \hspace*{1em}\texttt{"defect\_question\_numbers"} & \raggedright\texttt{[list of question numbers, empty if none]} & \\
    \promptsep{\dimexpr0.13\textwidth+8pt\relax}{\dimexpr0.77\textwidth+12pt\relax}
    & \hspace*{1em}\texttt{"reason"} & \raggedright\texttt{"one short sentence, empty if none"} & \\
    \midrule
    Judge & \texttt{"yes"} & \raggedright\texttt{the image clearly satisfies the question.} & \\
    \promptsep{\dimexpr0.13\textwidth+8pt\relax}{\dimexpr0.77\textwidth+12pt\relax}
    & \texttt{"no"} & \raggedright\texttt{the image clearly does NOT satisfy the question.} & \\
    \promptsep{\dimexpr0.13\textwidth+8pt\relax}{\dimexpr0.77\textwidth+12pt\relax}
    & \texttt{"irrelevant"} & \raggedright\texttt{the question does not apply or cannot be determined.} & \\
    \bottomrule
  \end{tabular}
\end{table*}

\begin{table*}[p]
  \centering
  \scriptsize
  \setlength{\tabcolsep}{4pt}
  \caption{\textbf{One Held-Out Requirement through Every Call.} One requirement of the held-out set. Prompt text is shortened with \ldots. The judge row scores one \method image at seed 42 with the requirement's question, the two questions below it, the partner version of each and four other questions.}
  \label{tab:prompt_example}
  \begin{tabular}{lp{0.40\textwidth}p{0.40\textwidth}@{}l@{}}
    \toprule
    Call & \raggedright Input & \raggedright Output &  \\
    \midrule
    Question DAG & \raggedright \texttt{A top down view of two cats curled up, sleeping. \ldots{} There is a feather toy just barely dangling over the white furred cat, further below is a multi-colored rug with different designs. \ldots} & \raggedright \texttt{Is there a feather toy in the image?}\newline \texttt{Is the feather toy dangling just barely over the white-furred cat?}\newline \texttt{Is the rug located further below the feather toy and the white-furred cat?}\newline \ldots &  \\
    \midrule
    Question type & \raggedright \texttt{Is there a feather toy in the image?} & \raggedright \texttt{existence} &  \\
    \midrule
    Partner edit & \raggedright The prompt and \texttt{Is there a feather toy in the image?} & \raggedright Kind B, \texttt{find} ``feather toy'', \texttt{replace} ``plush mouse'', \texttt{question\_flip} \texttt{Is there a plush mouse in the image?} &  \\
    \midrule
    Dependent questions & \raggedright \texttt{PARENT CHANGE: 'feather toy' -> 'plush mouse'} and each of the two questions below it & \raggedright \texttt{clear}, \texttt{Is the plush mouse dangling just barely over the white-furred cat?}\newline \texttt{clear}, \texttt{Is the rug located further below the plush mouse and the white-furred cat?} &  \\
    \midrule
    Partner checks & \raggedright $\cone$, $\ctwo$ (\ldots\texttt{There is a plush mouse just barely dangling}\ldots), the edit and the question pairs & \raggedright No defect of the three kinds; the requirement enters the set &  \\
    \midrule
    Judge & \raggedright A \method image and the ten questions & \raggedright \texttt{Q1: yes}, \texttt{Q2: no}, \texttt{Q3: yes}, \texttt{Q4: no}, \texttt{Q5: yes}, \texttt{Q6: no}, \texttt{Q7}--\texttt{Q10: yes} &  \\
    \bottomrule
  \end{tabular}
\end{table*}

\vspace{\baselineskip}
\noindent\textbf{Question DAG.} The model writes the DAG (\cref{lst:dag}).
\begin{lstlisting}[caption={Question DAG, system prompt. The fields of its output format are in Tab.~\ref{tab:prompt_outputs}.},label={lst:dag},captionpos=t,escapeinside={(*}{*)}]
You are an expert at analyzing text-to-image generation prompts. Your job is to decompose a complex image generation prompt into a list of simple yes/no verification questions WITH dependency information. These questions will later be used to check whether a generated image is faithful to the original prompt.

@@Guidelines:@@
- Each question should check exactly ONE visual attribute (object existence, color, spatial relationship, count, action, style, text content, etc.).
- Questions must be answerable by looking at the image alone (given the original prompt for context).
- Use clear, unambiguous language.
- Cover ALL important details mentioned in the prompt. Do not skip anything.
- Order questions from most important (core subject / objects) to least important (minor stylistic details).
- Do NOT ask about things not mentioned or implied by the prompt.

@@Dependency rules:@@
- Start with existence questions for each key object (e.g. "Is there a robot?").
- Attribute questions (color, style, pose, action) about an object MUST depend on that object's existence question.
- Relationship questions between two objects depend on BOTH objects' existence.
- A question can depend on multiple parent questions (list all parent ids).
- Root questions (no dependency) have "depends_on": [].

@@Output format:@@
Return ONLY a JSON array of objects. Each object has:
(*\textit{\textrm{[the three fields of Tab.~\ref{tab:prompt_outputs}]}}*)

@@Example for "A red cat sitting on a blue chair":@@
!![!!
  !!{"id": 0, "question": "Is there a cat in the image?", "depends_on": []},!!
  !!{"id": 1, "question": "Is the cat red?", "depends_on": [0]},!!
  !!{"id": 2, "question": "Is there a chair in the image?", "depends_on": []},!!
  !!{"id": 3, "question": "Is the chair blue?", "depends_on": [2]},!!
  !!{"id": 4, "question": "Is the cat sitting on the chair?", "depends_on": [0, 2]}!!
!!]!!

No explanation, no markdown fences. ONLY the JSON array.
\end{lstlisting}

\clearpage\lstset{abovecaptionskip=4pt,belowskip=3pt}
\noindent\textbf{Question Type.} The model labels each question with one of twelve types (\cref{lst:type}). The twelve category lines of the system prompt are in \cref{tab:prompt_categories}, and the ten few-shot lines of the user message are in \cref{tab:prompt_type_shots}.
\begin{lstlisting}[caption={Question type, system prompt. The twelve category lines are in Tab.~\ref{tab:prompt_categories}.},label={lst:type},escapeinside={(*}{*)},captionpos=t]
You label a yes/no verification question about an image with ONE category.

@@Categories (choose exactly one):@@
(*\textit{\textrm{[the twelve lines of Tab.~\ref{tab:prompt_categories}]}}*)

Output ONLY the single category word, lowercase, nothing else.
\end{lstlisting}

\begin{table}[t]
  \centering
  \scriptsize
  \setlength{\tabcolsep}{3pt}
  \caption{\textbf{The Twelve Question Types.} The category lines of \cref{lst:type}, one per row.}
  \label{tab:prompt_categories}
  \begin{tabular}{lp{0.74\columnwidth}}
    \toprule
    Type & Definition and examples in the prompt \\
    \midrule
    existence & \texttt{whether an object/subject is present ("Is there a dog?")} \\ \rowsep
    color & \texttt{the color of something ("Is the car red?")} \\ \rowsep
    material & \texttt{material/texture/surface ("Is the skin metallic?", "smooth?")} \\ \rowsep
    count & \texttt{quantity ("Are there exactly three?")} \\ \rowsep
    spatial & \texttt{position/relation/viewpoint ("Is it above?", "front view?")} \\ \rowsep
    action & \texttt{pose/action/motion ("Is the man running?")} \\ \rowsep
    style & \texttt{art style / rendering / medium ("Is it anime style?", "oil painting?")} \\ \rowsep
    text & \texttt{rendered text/letters/words in the image} \\ \rowsep
    lighting & \texttt{light/shadow/glow ("Is the lighting warm?")} \\ \rowsep
    setting & \texttt{scene/place/environment/background ("Is it a forest?")} \\ \rowsep
    mood & \texttt{mood/atmosphere/emotion ("Is the mood eerie?")} \\ \rowsep
    other & \texttt{none of the above} \\
    \bottomrule
  \end{tabular}
\end{table}

\begin{table}[t]
  \centering
  \scriptsize
  \setlength{\tabcolsep}{3pt}
  \caption{\textbf{Few-Shot Lines of the Question-Type Call.} The ten \texttt{QUESTION:}/\texttt{CATEGORY:} pairs of the user message.}
  \label{tab:prompt_type_shots}
  \begin{tabular}{p{0.72\columnwidth}l}
    \toprule
    Question & Category \\
    \midrule
    \texttt{Is there a dump truck in the image?} & \texttt{existence} \\ \rowsep
    \texttt{Is the dove white?} & \texttt{color} \\ \rowsep
    \texttt{Is the fish skin bioluminescent?} & \texttt{material} \\ \rowsep
    \texttt{Are there exactly four booster packs?} & \texttt{count} \\ \rowsep
    \texttt{Is the image taken from an above view?} & \texttt{spatial} \\ \rowsep
    \texttt{Is the man running through the field?} & \texttt{action} \\ \rowsep
    \texttt{Is the image styled as a 1995 video game screenshot?} & \texttt{style} \\ \rowsep
    \texttt{Is the overall mood lighthearted and playful?} & \texttt{mood} \\ \rowsep
    \texttt{Is the foreground in shadow?} & \texttt{lighting} \\ \rowsep
    \texttt{Is the scene set in a Nepalese field?} & \texttt{setting} \\
    \bottomrule
  \end{tabular}
\end{table}

\noindent\textbf{Partner Edit.} The model writes each partner with the system prompt below (\cref{lst:edit}). The user message starts with five few-shot examples, one per kind A--D and one refusal (\cref{tab:prompt_edit_shots}). It ends with the prompt $\cone$ and the question of its failed requirement, for which the model writes the partner. A code checker rejects a \texttt{replace} longer than six words, which keeps $\ctwo$ different from $\cone$ in one span only. A count edit must change the number and a relation edit must flip the relation word. Both must keep the noun unchanged.
\begin{lstlisting}[caption={Partner edit, system prompt. The fields of its output format are in Tab.~\ref{tab:prompt_outputs}.},label={lst:edit},captionpos=t,escapeinside={(*}{*)}]
You rewrite text-to-image prompts to create COUNTERFACTUAL pairs. The edited span will
also be used verbatim as a NEGATIVE PROMPT for the original image, so it must name ONE
object (with its attribute, relation or count) and nothing else.

You are given (1) the full original prompt and (2) ONE yes/no question about it that the
image model currently FAILS. Change the prompt so that ONLY that question flips from "yes"
to "no", and NOTHING else changes.

@@Four kinds of question. Decide the kind FIRST and report it in `kind`:@@
 @@(A) ATTRIBUTE question@@ ("Is the armor chainmail?", "Is the face molten?"): keep the noun,
     swap the attribute for a different, clearly visible one.
 @@(B) OBJECT / EXISTENCE question@@ ("Is there an open field?", "Is there a nautilus?"): swap
     the object itself for a different CONCRETE object of the same kind that fits the
     scene ("open field" -> "dense pine forest", "nautilus" -> "seahorse").
 @@(C) SPATIAL / RELATION question@@ ("Is the bin in front of the lamp?", "Is the cat on the
     left?", "Is the plane facing left?"): keep BOTH objects exactly as they are and change
     ONLY the relation word to its opposite: left <-> right, above <-> below, on top of <->
     underneath, in front of <-> behind, top <-> bottom, upper <-> lower, facing left <->
     facing right, inside <-> outside, near the camera <-> far from the camera. If the
     relation has no clean opposite (next to, beside, near, around, between), REFUSE.
 @@(D) COUNT question@@ ("Are there two streetlights?"): keep the object and change ONLY the
     number ("two streetlights" -> "three streetlights", "a single" -> "two"). Never swap
     the object.

@@RULES (a checker rejects violations):@@
1. `find` MUST be an EXACT substring of the original prompt (verbatim, once). For (A) it
   must contain the attribute AND the noun it modifies, e.g. "chainmail armor", "molten
   face"; if the attribute sits apart from its noun, extend `find` to the smallest span
   that includes the noun. For (B) it is the object phrase. For (C) it is the relation
   phrase including the noun it positions ("bin in front of the lamp", "on the left side").
   For (D) it is the number plus the noun ("two streetlights").
2. `replace`: for (A) keep that SAME noun and swap only the attribute; for (B) the new
   object phrase; for (C) the SAME nouns with the opposite relation word; for (D) the SAME
   noun with the new number. Put the noun in the `noun` field (for (C) the noun being
   positioned). `replace` is 1 to 6 words.
3. NEVER DELETE: `replace` must not be empty and must not merely drop the attribute.
4. Edit ONE span only. Do not touch unrelated words.
5. If reversing the question would contradict other words still in the prompt, REFUSE
   with decision "skip".
6. `question_flip`: the SAME question reworded to assert the NEW content
   ("Is the armor chainmail?" -> "Is the armor leather?", "Is the bin in front of the
   lamp?" -> "Is the bin behind the lamp?"). It must differ from the original.
7. LEFTOVER CHECK: if the same content survives anywhere outside `find` (repeat, tag list,
   paraphrase), pick a `find` that covers the only mention or REFUSE.

@@Output ONLY a JSON object, no markdown:@@
(*\textit{\textrm{[the fields of Tab.~\ref{tab:prompt_outputs}]}}*)
\end{lstlisting}
\begin{table*}[t]
  \centering
  \scriptsize
  \setlength{\tabcolsep}{3pt}
  \caption{\textbf{Few-Shot Examples of the Partner-Edit Call.} The five examples of the user message: prompt, failed question and expected output. Kind: A attribute, B object, C relation, D count, skip refusal.}
  \label{tab:prompt_edit_shots}
  \begin{tabular}{cp{0.30\textwidth}p{0.18\textwidth}cp{0.20\textwidth}p{0.16\textwidth}@{}l@{}}
    \toprule
    & Prompt & \raggedright Failed question & \raggedright Kind & \texttt{find} $\to$ \texttt{replace} & \raggedright \texttt{question\_flip} &  \\
    \midrule
    1 & \raggedright \ttfamily a portrait of a knight wearing chainmail armor, standing in a misty forest, golden hour light, 8k & \raggedright \ttfamily Is the knight wearing chainmail armor? & A & \raggedright \ttfamily "chainmail armor" \textrm{$\to$} "plain leather armor" & \raggedright \ttfamily Is the knight wearing leather armor? &  \\ \rowsep
    2 & \raggedright \ttfamily close-up portrait of a princess, jellyfish, nautilus, energy flows of water and fire, octane render & \raggedright \ttfamily Is there a nautilus element in the image? & B & \raggedright \ttfamily "nautilus" \textrm{$\to$} "seahorse" & \raggedright \ttfamily Is there a seahorse element in the image? &  \\ \rowsep
    3 & \raggedright \ttfamily A photo of a kitchen counter. A metal bin sits in front of a tall lamp, and a bowl of fruit is on the right. & \raggedright \ttfamily Is the metal bin in front of the lamp? & C & \raggedright \ttfamily "bin sits in front of a tall lamp" \textrm{$\to$} "bin sits behind a tall lamp" & \raggedright \ttfamily Is the metal bin behind the lamp? &  \\ \rowsep
    4 & \raggedright \ttfamily A street scene with two streetlights along the sidewalk, a red car parked, overcast sky & \raggedright \ttfamily Are there two streetlights in the image? & D & \raggedright \ttfamily "two streetlights" \textrm{$\to$} "three streetlights" & \raggedright \ttfamily Are there three streetlights in the image? &  \\ \rowsep
    5 & \raggedright \ttfamily a cyberpunk city street at night, teal and orange color scheme, rain, neon signs & \raggedright \ttfamily Does the image use a teal and orange color scheme? & skip & \multicolumn{2}{p{0.38\textwidth}}{\ttfamily (flipping the whole-image color scheme contradicts the neon signs and rain described elsewhere)} &  \\
    \bottomrule
  \end{tabular}
\end{table*}

\noindent\textbf{Dependent Questions.} For each question below the edited one, the model rewrites it or labels it ambiguous (\cref{lst:dependents}).
\begin{lstlisting}[caption={Dependent questions, system prompt. The fields of its output format are in Tab.~\ref{tab:prompt_outputs}.},label={lst:dependents},captionpos=t,escapeinside={(*}{*)}]
A text-to-image prompt was edited to flip ONE condition (its PARENT question).
A DEPENDENT question about the same prompt is now affected. Decide if it has a
clear opposite that a judge could verify in the image.

You are given: the parent change (from X to Y) and the dependent question.

- If the dependent question has a CLEAR, judge-verifiable opposite given the new
  direction, output decision "clear" and `question_flip` = the dependent
  question reworded to assert the NEW opposite direction.
  !!e.g. parent "dystopian -> utopian"; dependent "Are the ruins crumbling?" ->!!
       !!clear, "Is the garden blooming and pristine?"!!
- If the opposite is unclear/ambiguous (the dependent could go several ways, or
  can't be verified visually), output decision "ambiguous", question_flip null.
- question_flip must be DIFFERENT from the dependent question and must assert
  the NEW direction. Copying the dependent question unchanged is an error.

Output ONLY JSON: (*\textit{\textrm{[the two fields of Tab.~\ref{tab:prompt_outputs}]}}*)
\end{lstlisting}

\noindent\textbf{Partner Checks.} A requirement is dropped when any of the three defects is flagged (\cref{lst:checks}).
\begin{lstlisting}[caption={Partner checks, system prompt. The fields of its output format are in Tab.~\ref{tab:prompt_outputs}.},label={lst:checks},captionpos=t,escapeinside={(*}{*)}]
You are a strict data-quality checker for a text-to-image training dataset.

Each data point is a pair: an ORIGINAL prompt and a FLIPPED prompt. The flipped
prompt was made by replacing one piece of content in the original (the EDIT
line shows exactly what was replaced with what). Each pair also has questions:
every ORIGINAL question asks about the old content, and its FLIPPED question
must ask about the new content instead.

Find three kinds of defects. Judge only from the text below. Do not rewrite,
improve, or fix anything.

@@DEFECT 1 -- the edit creates a contradiction inside the flipped prompt.@@
The newly inserted content conflicts with content that is still present in the
flipped prompt, so both cannot be true of one scene at the same time.
!!Example: "the night sky" was replaced with "a bright blue sky", but the!!
!!flipped prompt still says "at night" and "the Milky Way glowing above".!!
!!A bright blue daytime sky cannot coexist with night and a visible Milky Way.!!
Only flag real conflicts. Unusual or fantastical combinations that could still
be drawn together in one image (a purple elephant in a kitchen) are NOT defects.

@@DEFECT 2 -- the old content survives elsewhere in the flipped prompt.@@
The edit was supposed to remove the old content, but the same content still
appears in another part of the flipped prompt -- either the same words or a
clear paraphrase.
!!Example: the original says "misty forest" twice. The edit changed only the!!
!!first one to "sunny forest"; the flipped prompt still contains "ancient misty!!
!!forest" later on. The old content ("misty") survived.!!
More real cases of this defect -- check all three patterns:
- Negation insertion: the edit inserted "no floating orbs", but a later part
  still describes "the glowing orbs drifting overhead". Saying "no X" while X
  is still described elsewhere is a defect.
- Tag-list survivor: the edit replaced "a dragon" with "a cat", but the tag
  list at the end still contains "dragon art".
- Paraphrase survivor: the edit changed "full body shot" to "close-up bust",
  but "full-length view" still appears -- the same content in different words.
- Flip already true: the NEW content already existed in the prompt before the
  edit. Example: the edit changed "small bowl" to "large bowl", but the prompt
  already mentioned "a large bowl" elsewhere; or the edit changed the left
  animal from "lioness" to "leopard", but a leopard was already standing on the
  right. The pair then tests nothing, which is the same defect.
Content that is merely related but different (e.g., "fog lamp" when "misty"
was removed) is NOT a defect.

@@DEFECT 3 -- a flipped question that does not actually flip.@@
Compare each ORIGINAL question with its FLIPPED question. They must ask about
different, mutually exclusive content, so that one image can never honestly
receive "yes" to both. It is a defect if the flipped question is identical to
the original, or asks about the same content in different words.
A FLIPPED question shown as "(none -- presence removal)" is NOT a defect.

@@OUTPUT@@
Answer with JSON only, no other text:
(*\textit{\textrm{[the JSON object with the fields of Tab.~\ref{tab:prompt_outputs}]}}*)
Evidence must be copied verbatim from the input and kept SHORT -- at most 15
words; quote only the decisive phrase, never whole sentences. Each evidence
value must be ONE single JSON string with exactly one opening and one closing
quote, like "phrase one + phrase two" -- never two quoted strings. When you are
genuinely unsure, set defect to true -- flagged pairs get a human review, but a
missed defect goes into training unchecked.
\end{lstlisting}

\newpage
\noindent\textbf{Judge.} The judge of \cref{app:judge} scores every image for the rewards, the verification of candidates and the evaluation (\cref{lst:judge}).
\begin{lstlisting}[caption={Judge, system prompt. The meanings of its three answers are in Tab.~\ref{tab:prompt_outputs}.},label={lst:judge},captionpos=t,escapeinside={(*}{*)}]
You are an impartial image quality judge. You will be given:
1. The original text-to-image prompt.
2. A list of yes/no verification questions about the image, each with a question id (Q1, Q2, ...).
3. The generated image.
@@Your task:@@ look at the image and answer ALL questions in order.
@@Rules:@@
- For each question, answer "yes", "no", or "irrelevant".
(*\textit{\textrm{[the meanings of "yes", "no" and "irrelevant" in Tab.~\ref{tab:prompt_outputs}]}}*)
- Output exactly one line per question, in question order: the question id, a colon, and the answer.
- Do NOT explain. No markdown. No extra lines.
@@Example output:@@
!!Q1: yes!!
!!Q2: no!!
!!Q3: irrelevant!!
\end{lstlisting}

\begin{figure*}[t]
  \centering
  \setlength{\abovecaptionskip}{\dimexpr\abovecaptionskip-6pt\relax}
  \includegraphics[width=\textwidth]{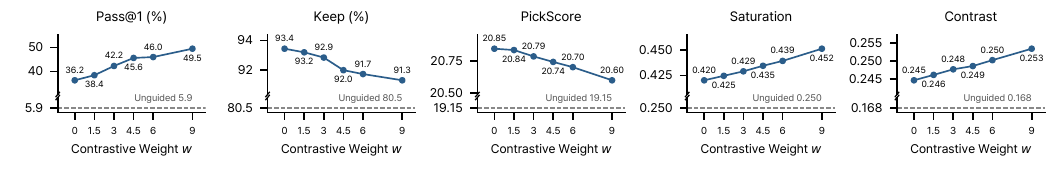}
  \caption{\textbf{Held-Out Scores and Image Statistics of the Contrastive Sampler for Each Contrastive Weight $w$.} Base weights, $s=4.5$, 40 steps, 200 held-out requirements with four seeds. Saturation: mean HSV saturation. Contrast: standard deviation of grayscale pixel values. $w=0$ is CFG. Dashed line: unguided sampler. Diagonal marks: cut y-axis.}
  \label{fig:w_sweep}
\end{figure*}

\section{Judge and DAG Gating}
\label{app:judge}
The judge is Qwen3.5-27B at temperature 0 with thinking disabled. One call carries the original prompt, the numbered questions of $Q$ and one $512\times512$ image. Besides $Q$, it asks the partner's version of the requirement's question and of each question below it. The judge returns one line per question. The prompt follows the one-shot judging prompt of Arena-T2I Hard~\cite{ban2026arenat2ihard}, with its rules and its three answers (yes, no or irrelevant). We change only the answer format, from a JSON array to one indexed line per question. The system prompt and the user-message template are in \cref{app:prompts}.

As in Arena-T2I Hard, an answer of irrelevant counts as no. A question then passes when the judge answers yes and every parent passes. To apply this rule, we ask every question as in DSG~\cite{cho2023dsg} and count a child as failed when any parent fails. A failure thus passes down to every descendant. Every pass in this paper follows this rule. It decides the share of $Q$ that the reward counts, the check of each candidate and the pass@1 and keep of evaluation. The Arena-T2I Hard score of \cref{tab:main} also uses the same prompt and the same rule on the checklist questions of the benchmark.

\section{Samplers and Candidates}
\label{app:sampler}
\subsection{Contrastive Weight of the Sampler}
\Cref{fig:w_sweep} varies the contrastive weight $w$ of the base-weight sampler from 0 to 9 at $s=4.5$. Pass@1 rises with every increase of $w$, from 36.2\% at $w=0$ to 49.5\% at $w=9$. Over the same range, keep and PickScore fall, whereas saturation and contrast rise. Using $\vold$ keeps the guidance term out of training (\cref{app:side}), but the injected image itself still becomes a training target. Its saturated colors can therefore pass to the policy. A larger $w$ would pass more of them, because its candidates are more saturated (\cref{fig:w_sweep}). \method thus uses a moderate weight, $w=4.5$, equal to $s$. At this weight, the saturation shift stays small. Training with DiffusionNFT alone raises the saturation of the base model from 0.250 to 0.397. \method adds only 0.020 on top of it (\cref{tab:ablation}).

\subsection{Pass Rates by Type}
\Cref{tab:sampler_type} gives the per-type pass@4 of the three base-weight samplers and the share of contrastive candidates that pass the judge during training. In both runs, fewer than 10\% of the candidates pass for existence, spatial, action, count, mood and lighting requirements.

\begin{table}[h]%
  \centering
  \setlength{\abovecaptionskip}{\dimexpr\abovecaptionskip-4pt\relax}
  \scriptsize
  \setlength{\tabcolsep}{3pt}
  \caption{\textbf{Pass@4 by Type and the Pass Share of Contrastive Candidates during Training.} Pass@4 and shares are in \%. $n$: held-out requirements of the type. Unguided, CFG, Contrastive: pass@4 of the base-weight samplers. The last two columns give passing candidates / candidates drawn (share) over all of training, for injection alone at $K=8$ and for \method.}
  \label{tab:sampler_type}
  \begin{tabular}{lrccccr}
    \toprule
    Type & $n$ & Unguided & CFG & Contrastive & Injection alone & \method \\
    \midrule
    Existence & 102 & 21 & 64 & 71 & 122/1720 (7\%) & 91/1408 (6\%) \\
    Material & 26 & 19 & 81 & 85 & 70/344 (20\%) & 78/352 (22\%) \\
    Spatial & 13 & 15 & 54 & 62 & 33/456 (7\%) & 13/360 (4\%) \\
    Style & 13 & 15 & 23 & 62 & 44/152 (29\%) & 37/208 (18\%) \\
    Action & 11 & 36 & 73 & 64 & 3/256 (1\%) & 13/216 (6\%) \\
    Other & 9 & 22 & 67 & 89 & 46/176 (26\%) & 14/136 (10\%) \\
    Color & 6 & 33 & 83 & 83 & 10/104 (10\%) & 10/88 (11\%) \\
    Count & 6 & 17 & 50 & 50 & 1/48 (2\%) & 5/80 (6\%) \\
    Text & 6 & 0 & 83 & 100 & 10/72 (14\%) & 4/64 (6\%) \\
    Mood & 5 & 0 & 80 & 80 & 0/120 (0\%) & 2/120 (2\%) \\
    Lighting & 2 & 50 & 0 & 50 & 0/8 (0\%) & 0/8 (0\%) \\
    Setting & 1 & 0 & 0 & 0 & 7/24 (29\%) & 3/8 (38\%) \\
    \bottomrule
  \end{tabular}
\end{table}

\section{Guided Velocity of Injected Images}
\label{app:side}
If an injected image used the guided velocity of its sampler instead of $\vold$, its optimum in \cref{eq:target} would gain a guidance term. We evaluate $v_{g}$ of \cref{eq:contrast} with the sampling policy and write $g=v_{g}-\vold$ for the guidance offset. Replacing $\vold$ by $\vold+g$ in \cref{eq:target} gives
\begin{equation}
  v_\theta^{\ast}=\vold+(2r_i-1)\,\big(v^{(i)}-\vold\big)+2(1-r_i)\,g.
  \label{eq:guidedref}
\end{equation}
The offset enters once through $\vold$ and is subtracted ${2r_i-1}$ times through the difference $v^{(i)}-\vold$. This leaves ${2(1-r_i)\,g}$ in the optimum of every injected image with $r_i<1$. Written with $v_{g}$, the optimum is ${(2r_i-1)\,v^{(i)}+2(1-r_i)\,v_{g}}$. The image thus also regresses $v_\theta$ onto the guided velocity at its noised points with a weight of ${2(1-r_i)}$. With the unguided $\vold$ this term is absent. At $r_i=1$ both choices give $v_\theta^{\ast}=v^{(i)}$.

\section{Paired Bootstrap}
\label{app:bootstrap}
To compare two runs, we pair them on the same prompts. On the held-out set, each of the 200 requirements gives one value per run: the mean over its four images for pass@1, keep and All-Q, and whether any image passes for pass@4. We resample the 200 differences between the runs with replacement 100,000 times with a fixed seed. The 2.5th and 97.5th percentiles of the resampled means form the 95\% interval. The external benchmarks pair the runs on each prompt in the same way, with 4,000 resamples. GenEval has six tasks and scores the mean of their accuracies. We therefore resample the prompts within each of the six tasks and average them, as the score does.

\setlength{\intextsep}{9pt plus 2pt minus 2pt}
\section{Training Details and Cost}
\label{app:injection}
\label{app:cost}
\paragraph{Training Settings.}
As in the public code of DiffusionNFT~\cite{zheng2025diffusionnft}, training adds $\lambda\,\|v_\theta-\vref\|^2$ to \cref{eq:nft}. This term keeps the trained velocity close to $\vref$, the velocity of the frozen base model. \Cref{tab:settings} lists the settings that all trained models share.

\begin{table}[!h]
  \centering
  \setlength{\abovecaptionskip}{\dimexpr\abovecaptionskip-4pt\relax}
  \scriptsize
  \setlength{\tabcolsep}{3pt}
  \caption{\textbf{Training Settings Shared by All Trained Models.} Candidate and replay settings apply to the runs that use them.}
  \label{tab:settings}
  \begin{tabular}{ll}
    \toprule
    Setting & Value \\
    \midrule
    Base model & Stable Diffusion 3.5 Medium \\
    Adapter & LoRA, rank 32, $\alpha=64$ \\
    Resolution & $512\times512$ \\
    Optimizer, learning rate & AdamW, $3\times10^{-4}$ \\
    Optimizer $(\beta_1,\beta_2)$ & $(0.9,0.999)$ \\
    Weight decay, gradient clipping & $10^{-4}$, 1.0 \\
    Training steps & 100 \\
    Requirements per step & 48 \\
    Images per group $N$ & 24 \\
    Group sampler & 10 steps, second order, unguided \\
    Timesteps per image in the loss & 9 \\
    DiffusionNFT $\beta$, advantage clip & 1, 5 \\
    Reference weight $\lambda$ & $10^{-4}$ \\
    Quality scores (weight 1) & CLIPScore, PickScore$/26$, HPSv2.1 \\
    Candidates & $K=8$, $s=w=4.5$, 40 steps \\
    Replay buffer & $B=4$ \\
    \bottomrule
  \end{tabular}
\end{table}

\paragraph{Compute.}
One DiffusionNFT step costs $48\times24\times10$ forward passes for the training groups and $48\times24\times9\times3$ for the update, 42,624 in all. The update evaluates $v_\theta$, $\vold$ and $\vref$ at nine of the ten sampler timesteps of each image, as in the public code of DiffusionNFT. A contrastive candidate needs three velocities per step (unconditional, $\cone$ and $\ctwo$ in \cref{eq:contrast}) and costs $3\times40=120$ passes. A CFG candidate needs two and costs 80. Over training, \method draws 3,048 candidates, which brings its NFE to 1.086 times that of DiffusionNFT. Its 210 replayed images replace images of their groups and add no passes. Judge calls add $K$ per zero-success group, about 30 per step for \method (\cref{tab:cost}).

\begin{table}[!h]
  \centering
  \setlength{\abovecaptionskip}{\dimexpr\abovecaptionskip-4pt\relax}
  \scriptsize
  \setlength{\tabcolsep}{3pt}
  \caption{\textbf{Training Cost.} NFE per step: network forward passes per training step, averaged over training. Relative: ratio to DiffusionNFT. Judge calls: images sent to the judge per step.}
  \label{tab:cost}
  \begin{tabular}{lccc}
    \toprule
    & NFE per step & Relative & Judge calls \\
    \midrule
    DiffusionNFT & 42,624 & 1.00 & 1,152 \\
    \textbf{\method} & 46,282 & 1.09 & 1,182 \\
    \bottomrule
  \end{tabular}
\end{table}

\section{A Larger Judge for Scoring and Training}
\label{app:evaluators}
\label{app:judge122b}
To check that the gains do not depend on the judge that scores them, we rescore the held-out images with Qwen3.5-122B-A10B~\cite{qwen2026qwen35} in FP8, using the prompt and the gating of \cref{app:judge}. For each of the base model, DiffusionNFT and \method, the judge scores the four images of each of the 200 held-out requirements (\cref{tab:judge122b}). Under this judge, \method differs from DiffusionNFT on keep and All-Q.

\begin{table}[!h]
  \centering
  \setlength{\abovecaptionskip}{\dimexpr\abovecaptionskip-4pt\relax}
  \scriptsize
  \setlength{\tabcolsep}{2.2pt}
  \caption{\textbf{Held-Out Images Rescored by a Larger Judge.} All columns are in \%. Qwen3.5-27B is the training judge. Base: unguided. $^{*}$: the 95\% paired interval of \method minus DiffusionNFT excludes zero. \textbf{Bold}: highest value in each column.}
  \label{tab:judge122b}
  \begin{tabular}{lcccccccc}
    \toprule
    & \multicolumn{4}{c}{Qwen3.5-27B} & \multicolumn{4}{c}{Qwen3.5-122B-A10B} \\
    \cmidrule(lr){2-5}\cmidrule(lr){6-9}
    & Pass@1 & Pass@4 & Keep & All-Q & Pass@1 & Pass@4 & Keep & All-Q \\
    \midrule
    Base & 5.9 & 19.5 & 80.5 & 51.7 & 18.4 & 44.5 & 81.3 & 59.4 \\
    DiffusionNFT & 39.8 & 65.5 & 95.2 & 74.9 & 55.2 & 81.0 & 96.1 & 82.2 \\
    \textbf{\method} & \textbf{43.9}$^{*}$ & \textbf{71.0} & \textbf{95.7} & \textbf{77.3}$^{*}$ & \textbf{57.2} & \textbf{84.0} & \textbf{97.1}$^{*}$ & \textbf{83.6}$^{*}$ \\
    \bottomrule
  \end{tabular}
\end{table}

\label{app:larger_judge}
To test the training judge as well, we train DiffusionNFT and \method again with Qwen3.5-122B-A10B as the judge of the reward and of the candidate verification, with every other setting unchanged (\cref{tab:larger_judge}). \method raises held-out pass@1 and pass@4 over DiffusionNFT, 57.0\% and 81.5\% against 52.9\% and 78.5\%.

\begin{table}[!h]
  \centering
  \setlength{\abovecaptionskip}{\dimexpr\abovecaptionskip-4pt\relax}
  \scriptsize
  \setlength{\tabcolsep}{3pt}
  \caption{\textbf{Training with a Larger Judge.} Training judge: the judge of the reward and of the candidate verification. All columns are in \% on the 200 held-out requirements, scored by Qwen3.5-122B-A10B. Base: unguided. $^{*}$: the 95\% paired interval from DiffusionNFT with the same training judge excludes zero. \textbf{Bold}: highest value in each column within each training judge.}
  \label{tab:larger_judge}
  \begin{tabular}{lcccc}
    \toprule
    & Pass@1 & Pass@4 & Keep & All-Q \\
    \midrule
    Base & 18.4 & 44.5 & 81.3 & 59.4 \\
    \midrule
    \multicolumn{5}{l}{\emph{Training judge: Qwen3.5-27B (the runs of \cref{tab:main})}} \\
    DiffusionNFT & 55.2 & 81.0 & 96.1 & 82.2 \\
    \textbf{\method} & \textbf{57.2} & \textbf{84.0} & \textbf{97.1}$^{*}$ & \textbf{83.6}$^{*}$ \\
    \midrule
    \multicolumn{5}{l}{\emph{Training judge: Qwen3.5-122B-A10B}} \\
    DiffusionNFT & 52.9 & 78.5 & 95.4 & 81.9 \\
    \textbf{\method} & \textbf{57.0}$^{*}$ & \textbf{81.5} & \textbf{95.7} & 81.9 \\
    \bottomrule
  \end{tabular}
\end{table}

\section{Longer Training}
\label{app:scale}
\label{app:steps200}
\begin{figure}[!h]
  \centering
  \setlength{\abovecaptionskip}{\dimexpr\abovecaptionskip-6pt\relax}
  \vspace{6pt}
  \includegraphics[width=\columnwidth]{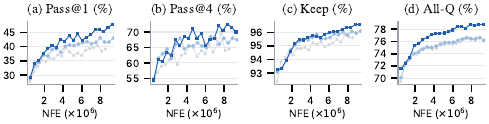}
  \caption{\textbf{Held-Out Scores with Longer Training.} (a)--(d)~Held-out pass@1, pass@4, keep and All-Q. NFE counts training forward passes with candidates. \textcolor{fignftgrey}{Gray}, \textcolor{figinjgreen}{light blue} and \textcolor{figcofired}{blue} lines are DiffusionNFT, DiffusionNFT + contrastive injection and \method.}
  \label{fig:steps200}
\end{figure}

To test whether the gains hold with longer training, we continue DiffusionNFT, DiffusionNFT + contrastive injection and \method for twice as long as in \cref{sec:exp}, with the other settings of \cref{tab:settings} (\cref{fig:steps200}). \method stays above both runs on held-out pass@1 and All-Q throughout the added steps. At that length, \method leads DiffusionNFT + contrastive injection by 4.9 pp on pass@1 (47.9\% vs.\ 43.0\%) and DiffusionNFT by 2.1 pp on All-Q (78.8\% vs.\ 76.7\%).

\end{document}